\documentclass[letterpaper]{article} 
\usepackage{aaai2027}  
\usepackage[hyphens]{url}  
\usepackage{graphicx} 
\usepackage{natbib}  
\usepackage{caption} 
\usepackage{algorithm}
\usepackage{algorithmic}

\usepackage{adjustbox}
\usepackage{multirow}
\usepackage{amsmath}
\usepackage{amssymb} 

\usepackage{newfloat}
\usepackage{listings}
\DeclareCaptionStyle{ruled}{labelfont=normalfont,labelsep=colon,strut=off} 
\floatstyle{ruled}
\newfloat{listing}{tb}{lst}{}
\floatname{listing}{Listing}

\usepackage{booktabs}
\usepackage[safe]{tipa} 

\title{Each Base Learner Should Have Unique Features: Interpretable Stacked Generalization in Audio-based Developmental Health Screening}
\author{
    Paulo Mario P. Medina,
    Lanz Railey Fermin,
    James Patrick Verdan,
    Jose Marie Antonio Miñoza,\\
    Sebastian C. Ibañez,
    Erika Fille T. Legara
}
\affiliations{
    Education Center for AI Research\\
    pmmedina@seameo-innotech-ecair.org, lfermin@seameo-innotech-ecair.org, jpverdan@seameo-innotech-ecair.org, jmaminoza@seameo-innotech-ecair.org, sibanez@seameo-innotech-ecair.org, eflegara@seameo-innotech-ecair.org
    
}

\begin{document}

\maketitle

\begin{abstract}
Learning and communication disorders affect approximately 5\% and 8--9\% of children worldwide, respectively, yet many remain unidentified due to limited access to developmental and allied health specialists. In the Philippines, 61\% of students with disabilities in the public education system lack formal diagnoses, two out of three teachers report insufficient training to screen students, and practical constraints limit specialist deployment. To address these challenges, in partnership with specialists, we co-developed \textbf{SABAY} (\textbf{S}creening using \textbf{AI}-\textbf{B}ased \textbf{A}ssistance for \textbf{Y}oung Children), an end-to-end AI-assisted screening system that collects children's speech through a specialist-validated gamified application, analyzes recordings using a novel interpretable stacked generalization framework, and visualizes screening results through an interactive dashboard for targeted specialist deployment. Unlike conventional stacking approaches, the proposed framework trains each base learner on a distinct speech feature group (vocal, prosody, articulation, and Mel-frequency cepstral coefficient (MFCC)), improving interpretability while maintaining predictive performance. Evaluated using a five-fold group stratified cross-validation on a dataset of 81 children (45 with learning disorders or difficulties and 46 with communication disorders or difficulties), SABAY achieved mean recalls of $0.85$ (F1 = $0.83$) for learning disorders and $0.97$ (F1 = $0.82$) for communication disorders. These quantitative results are complemented by a Likert-scale survey of 5 test administrators who rated the AI-assisted screening tool significantly higher on end goal alignment ($p=0.0625$), sense of fulfillment ($p=0.0625$), ease of administration ($p=0.0938$), and time-efficiency ($p=0.0938$) than existing screening tools.
\end{abstract}

\begin{links}
    \link{Code}{https://github.com/cair-philippines/sabay}
\end{links}

\section{Introduction}

\begin{figure*}
    \centering
    \includegraphics[width=0.90\linewidth]{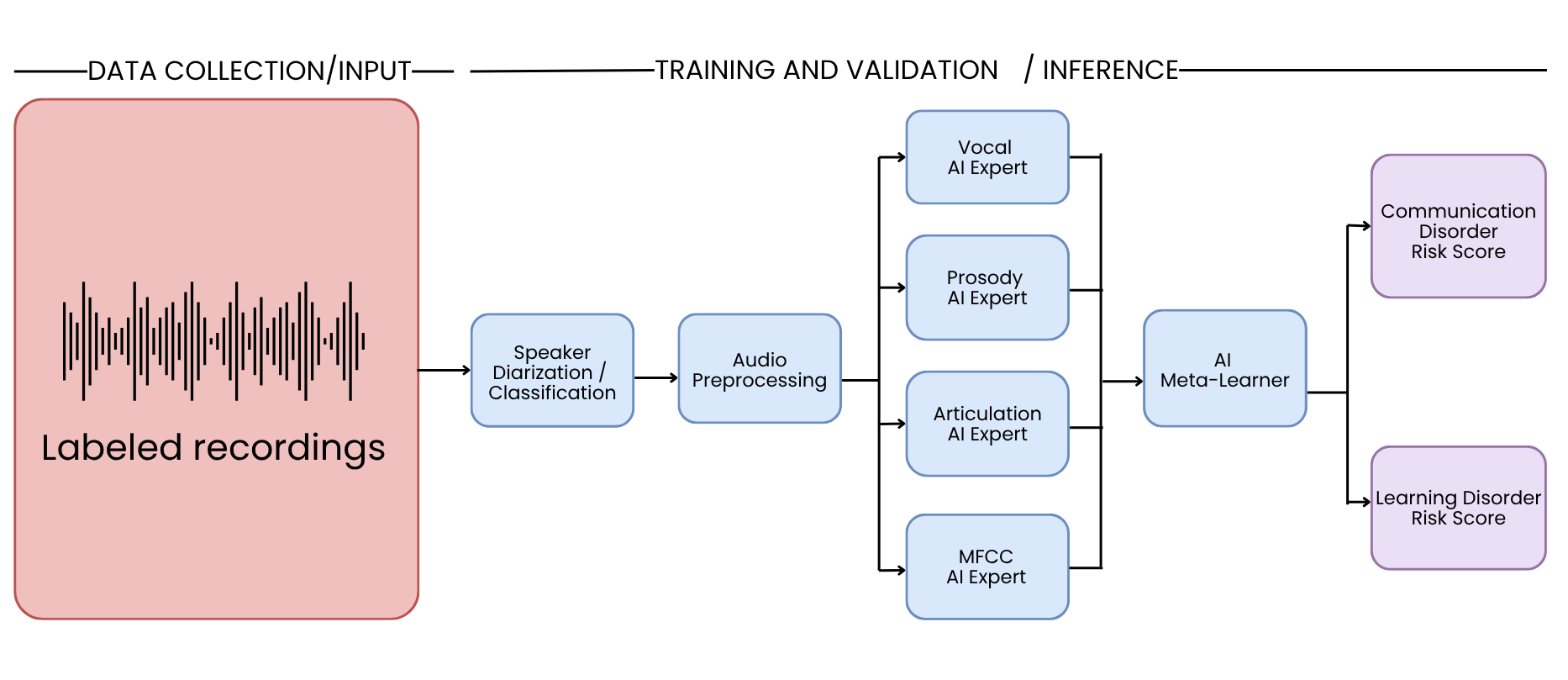}
    \caption{\textbf{SABAY's} modified stacked generalization pipeline where each specialist-validated, speech domain AI expert contributes to the risk score predictions of the meta-learner.}
    \label{fig:ai_pipeline}
\end{figure*}

Learning disorders (LD) are neurodevelopmental conditions characterized by persistent difficulties in reading, writing, or mathematics despite normal intellectual ability and adequate educational opportunity \citep{aslam2026learning}. Communication disorders (CD) involve impairments in verbal or nonverbal communication \citep{ASHA1993Definitions}. They affect approximately 5\% and 8--9\% of children worldwide, respectively, and can adversely impact academic achievement and long-term socioeconomic outcomes if left unidentified \citep{NIDCD2025QuickStatistics, aslam2026learning, PATEL2025100022}.

Early identification remains challenging in the Philippines. Aside from instruction, teachers are expected to administer screening tools such as the Early Childhood Care and Development (ECCD) Checklist and the Multi-Factored Assessment Tool (MFAT), which require approximately 45 minutes and 2 hours per student, respectively \citep{LlegoECDChecklist, LlegoMFAT}. Moreover, 61\% of students with disabilities in the Department of Education are identified solely through observed manifestations rather than formal diagnoses, two-thirds of teachers report insufficient screening training, and as of 2022, there are only 99 developmental pediatricians who can serve roughly 14 million public elementary school students nationwide \citep{EDCOM22025Disabilities, Valenzuela2022, DepEdEnrollmentData2022}. These challenges motivated the enactment of the Inclusive Education Act (Republic Act No.~11650), which mandates systems for identifying, referring, and supporting students with disabilities \citep{RepublicAct11650}.

To help address these challenges and support the country's initiative, we collaborated with developmental and allied health specialists to develop \textbf{SABAY} (\textbf{S}creening using \textbf{AI}-\textbf{B}ased \textbf{A}ssistance for \textbf{Y}oung Children), an end-to-end AI-assisted screening system that (1) screens children for learning and communication disorders using speech analysis, (2) provides teachers with an intuitive screening application requiring minimal training, and (3) supports more targeted deployment of specialists through AI-assisted risk assessment. The name \textbf{SABAY}, meaning ``together'' in Filipino, reflects the goal of enabling children with developmental disorders to learn alongside their typically developing peers.

Beyond the screening system itself, this work makes two methodological contributions. First, we present an end-to-end interdisciplinary framework for developing AI-assisted developmental screening systems, spanning data collection, annotation, model development, and dashboard deployment. Second, we propose a feature-specialized stacked generalization framework in which each base learner\footnote{The word \textit{learner} in this study would only be referring to a machine learning model.} is trained on a clinically meaningful speech domain rather than a shared feature representation, improving interpretability while maintaining competitive predictive performance.

\section{Review of Related Literature}

\paragraph{Existing AI Screening Systems.}
AI-assisted screening systems for neurodevelopmental disorders have primarily focused on autism spectrum disorder \citep{wankhede2024leveraging}, with comparatively fewer studies addressing learning and communication disorders. Existing approaches for dyslexia screening have utilized handwriting \citep{spoon2019towards, alqahtani2023detection}, neuroimaging \citep{alkhurayyif2024deep}, eye-tracking \citep{sedmidubsky2024etdd70}, and speech recordings. Among speech-based approaches, traditional machine learning on MFCCs \citep{tacs2023machine} and convolutional neural networks on spectrograms \citep{hussein2024classification} have demonstrated promising performance. However, these systems generally target a single disorder and rely on a single speech representation. In contrast, \textbf{SABAY} jointly screens learning and communication disorders using multiple complementary speech representations.

\paragraph{Audio-based Feature Engineering.}
Speech contains multiple clinically meaningful feature domains beyond MFCCs. Voice quality features (e.g., jitter, shimmer, and HNR) have been associated with phonological disorders \citep{wertzner2005analysis}, prosodic features (e.g., pause behavior, speech rate, and pitch) have been linked to oral reading fluency \citep{Dimzon2023}, and ASR-based articulatory features have been used to assess speech sound disorders \citep{ahn2025automatic}. Furthermore, MFCCs remain among the most effective spectral representations for speech disorder classification \citep{safdar2023prediction, abubakar2024stutternet}. Rather than combining these features into a single representation, \textbf{SABAY} models each speech domain as a specialized expert.

\paragraph{Stacked Generalization.}
Stacked generalization combines the predictions of multiple base learners using a meta-learner to improve predictive performance \citep{WOLPERT1992241}. Subsequent work established the effectiveness of simple meta-learners \citep{Ting_1999}, highlighted the influence of the strongest base learner \citep{Seewald2002}, and demonstrated the importance of probability calibration \citep{Mulesa2026}. Although stacking has been successfully applied to healthcare prediction tasks \citep{Naimi2018, diagnostics15121467, Kablan2023}, existing approaches typically train all base learners on the same feature representations. In contrast, \textbf{SABAY} trains each base learner on a distinct, clinically meaningful speech feature group, enabling interpretable feature-specialized experts for developmental health screening.

\section{Methods}

\begin{figure*}
    \centering
    \includegraphics[width=0.90\linewidth]{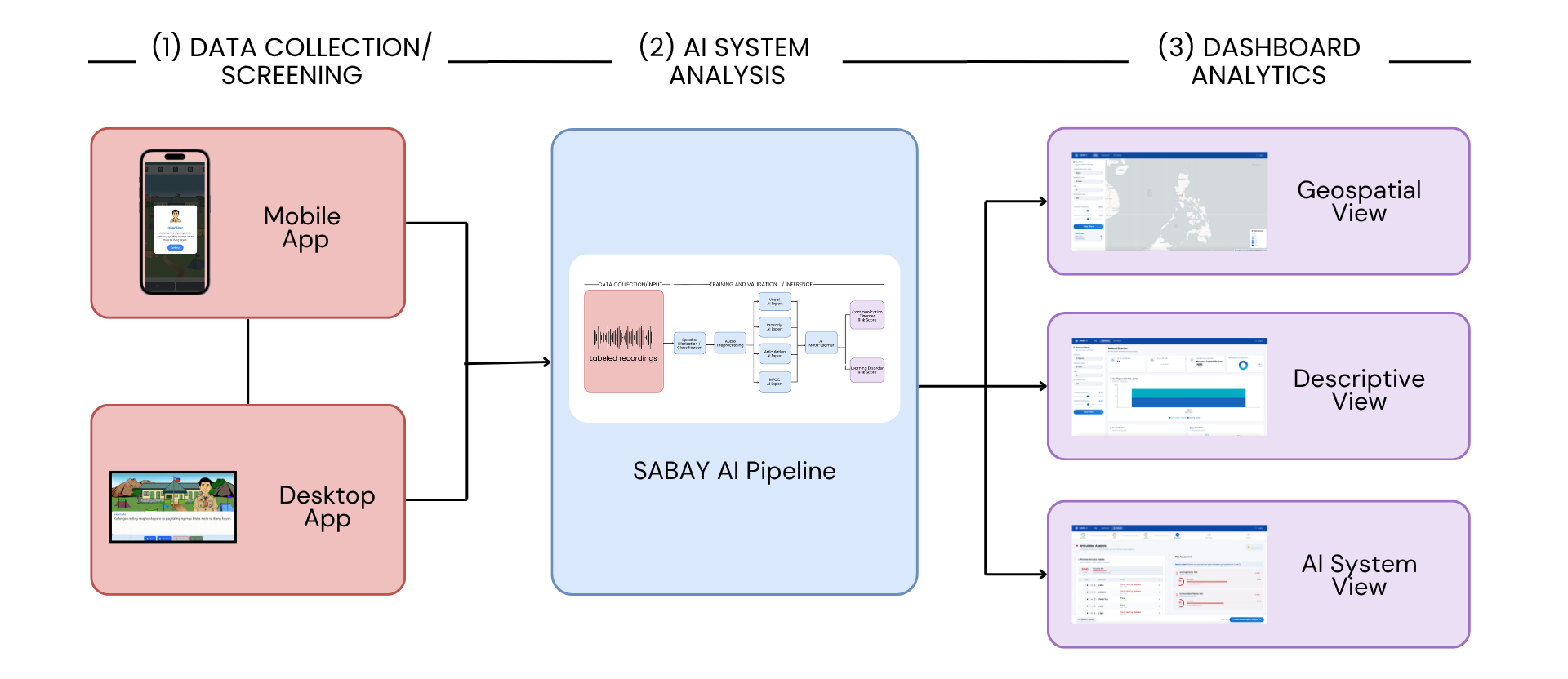}
    \caption{\textbf{SABAY's} end-to-end AI system where data is collected from the mobile and desktop applications, processed using the AI pipeline, and visualized using the web dashboard.}
    \label{fig:system}
\end{figure*}

\subsection{Data Collection}

\subsubsection{School Selection and Sampling}

Schools were ranked using the Disorder Maximization Score (DMS):
\begin{equation}
    DMS_{s} = \sum_{d \in D} w_{d}^{DMS}\frac{n_d}{\max(N_d)},
\end{equation}
where $D$ is the set of disorders and difficulties of interest, $n_d$ is the number of first grade students with disorder $d$ in a school $s$ where $n_d \in N_{d}$, and $w_d^{DMS}$ is its corresponding weight for DMS.

To encourage balanced representation across sexes, the DMS was augmented using the Gender Distribution Augmentation Score (GDAS):
\begin{equation}
    GDAS_{s} = \sum_{d \in D} w_d^{GDAS}
    \left(1-\left|\frac{n_d^{male}-n_d^{female}}{n_d}\right|\right),
\end{equation}

\begin{equation}
    GDA\text{-}DMS_{s} = DMS_{s} + GDAS_{s}.
\end{equation}

The two highest-ranked schools in the National Capital Region (NCR) were selected. Each school was then instructed to recruit at most 50 second-grade elementary students using purposive sampling, with approximately equal numbers of typically developing students and students with disorders.

NCR was selected because it hosts a geographically diverse student population, with many families originating from different regions of the Philippines. First-grade enrollment data were used in computing the school scores, as these students were expected to comprise the second-grade cohort during the scheduled data collection period. Following the recommendation of our specialist collaborators, second-grade students were selected as participants to minimize the influence of limited formal language instruction, which is more prevalent among kindergarten and first-grade students, on the AI system's predictions.

\subsubsection{Ethics and Informed Consent}

Written informed consent was obtained from the parents or legal guardians of all participants. School administrators distributed study information and consent forms describing the study objectives and the intended research use of the collected data. Due to the sensitivity of the developmental health data used to train \textbf{SABAY}, the dataset used in this study will not be shared.

\subsubsection{Participants}

\begin{table}[t]
\centering
\footnotesize
\begin{tabular}{llc}
\toprule
\multirow{2}{*}{\textbf{Variable}}
 & \multirow{2}{*}{\textbf{Level}} 
 & \textbf{Total Sample} \\
 & & \textbf{($n=81$)} \\
\midrule

\multirow{2}{*}{L. Disorder/Difficulty}
& With & 45 (55.56\%) \\
& Without & 36 (44.44\%) \\

\midrule

\multirow{2}{*}{C. Disorder/Difficulty}
& With & 46 (56.79\%) \\
& Without & 35 (43.21\%) \\

\midrule

\multirow{2}{*}{Sex}
& Male & 59 (72.84\%) \\
& Female & 22 (27.16\%) \\

\midrule

Age (years)
& Mean $\pm$ SD & 7.57 $\pm$ 0.89 \\

\bottomrule
\end{tabular}
\caption{Participant characteristics ($n=81$).}
\label{tab:participant_characteristics}
\end{table}

Table \ref{tab:participant_characteristics} summarizes the participant characteristics. Note that students experiencing either disorder or difficulty are used as the positive class in the study. The tags for learning and communication disorders were provided by allied health and medical specialists, specifically, speech language pathologists and developmental pediatricians, through formal clinical diagnostic protocols. On the other hand, the tags for learning and communication difficulties were provided by teachers through an existing assessment tool entitled \textit{Multi-factored Assessment Tool} or MFAT and \textit{Early Childhood Care Development Checklist} or ECCD Checklist by the country's Department of Education.

Both learning disorder/difficulty and communication disorder/difficulty exhibited only mild class imbalance, which was addressed using inverse class weighting during model training. Age and sex were recorded for descriptive purposes but were not used as model inputs. 

\subsubsection{Instrument Development}

The screening instrument was developed with a special needs education teacher, a speech-language pathologist, a general pediatrician, and a physician specializing in health AI. Following clinical recommendations, the instrument was based on the Department of Education's Philippine Informal Reading Inventory (PHIL-IRI) to ensure grade-appropriate Filipino words, pictures, and themes \citep{Llego2018}.

The instrument consisted of one spontaneous vocalization task, five picture naming tasks, five word dictation tasks, and five nonsense word dictation tasks.

\subsubsection{Data Collection Application}

The instrument was implemented as both desktop and mobile applications. Besides audio recordings, the applications collected each student's learner reference number (LRN), school identifier, age, and sex.

To improve engagement, the application adopted a visual-novel format in which students completed speech-based tasks as a scout and received a virtual medal upon completion.

\subsubsection{Administrator Training}

Prior to deployment, Department of Education personnel participated in a half-day training covering application usage and data collection procedures. Furthermore, participating schools were inspected for data collection feasibility and were given orientations on how the data collection would be conducted.

\subsubsection{Data Security}

Completed recordings were uploaded to cloud storage. Audio files were encrypted using AES, while the AES key and initialization vector (IV) were secured using RSA prior to transmission.

\subsection{Data Annotation}

Audio recordings were annotated in Label Studio by two annotators \citep{Label_Studio}. Voice activity segmentation was first performed, after which each speech segment was labeled as either teacher or student. If it belongs to a student, the speech segment is transcribed by one of the annotators.

For both segmentation and speaker labeling, inter-annotator agreement was evaluated using soft-gamma agreement on 100 randomly selected recordings, 50 from each annotator's assignment, annotated independently by both annotators \citep{Titeux2021}:

\begin{equation}
    \forall s \in c,\;
    \gamma = 1-\frac{\delta(s)}{\delta_e(c)},
\end{equation}
where $s$ denotes the annotation set for corpus $c$, $\delta(\cdot)$ the observed disagreement, and $\delta_e(\cdot)$ the expected disagreement by chance.

Soft-gamma was selected because it accommodates temporal boundary mismatches and one-to-many correspondences between annotation segments by computing an optimal alignment, making it well suited for audio segmentation tasks \citep{Titeux2021,mathet-etal-2015-unified}.

\subsection{AI Model System Training}

\subsubsection{Speaker Diarization and Classification}

To isolate student speech from classroom recordings, we evaluated multiple speaker diarization pipelines (XGBoost, MarbleNet, PyAnnote, and Sortformer) together with two speaker classification approaches (VoxCeleb embeddings with FAISS and Wav2Vec2) \citep{jia2021marblenetdeep1dtimechannel, park2025sortformernovelapproachpermutationresolved, bredin2019pyannoteaudioneuralbuildingblocks, Nagrani_2017, douze2025faisslibrary}. Hyperparameters were optimized through cross-validation using precision as the primary model selection criterion and F1 score as the secondary criterion. Classification thresholds were tuned using F1 score as the tuning criterion. The best-performing diarization and classification models were combined into a unified pipeline to extract student-only speech segments.

\subsubsection{Audio Preprocessing}

Extracted student speech segments were denoised using \texttt{noisereduce} \citep{sainburg2024noisereducedomaingeneralnoise} and loudness-normalized using \texttt{pyloudnorm} \citep{steinmetz2021pyloudnorm} prior to feature extraction.

\subsubsection{Audio Feature Engineering}

Audio features were extracted using \texttt{Librosa} \citep{McFee2015}, \texttt{NumPy}, \texttt{pyloudnorm}, and \texttt{Praat-Parselmouth} \citep{JADOUL20181}. To promote interpretability, features were grouped into four clinically meaningful speech domains: \emph{vocal}, \emph{prosodic}, \emph{articulatory}, and \emph{MFCC}. Each completed speech task generated one feature vector, yielding up to 16 feature rows per student, together with task-specific identifiers.

\paragraph{Vocal Features.}
Following \citet{URREHMAN2024108047}, vocal features included local shimmer, local jitter, and the mean and standard deviation of the harmonics-to-noise ratio (HNR) \citep{Boersma2001Speak, VanLieshout2003, Styler2021}.

\paragraph{Prosodic Features.}
Building upon \citet{Dimzon2023, doi:10.1504/IJTEL.2023.127939}, prosodic features included pause count, lag time, total excursion, frequency range, pitch statistics, loudness statistics, speech duration, and speech rate.

\paragraph{Articulatory Features and ASR Ablation.}
Word recordings were transcribed using OpenAI Whisper (\texttt{large-v3}), selected through an Automatic Speech Recognition (ASR) model ablation. We evaluated two multilingual ASR models (Whisper and Massive Multilingual Speech/MMS) and two ASR models pretrained on Filipino corpus (FastConformer and Wav2Vec2) \citep{pratap2023scalingspeechtechnology1000, rekesh2023fastconformerlinearlyscalable}.

Guided by prior work and specialist consultation \citep{Dimzon2023, doi:10.1504/IJTEL.2023.127939, Jadoul02012024, Stehr2018}, we extracted first- and second-formant statistics, Levenshtein distance, and vowel-space perimeter and area. Formant frequencies were transformed to the Bark scale following \citet{Stehr2018}. To the best of our knowledge, this is the first AI-assisted developmental health screening framework to incorporate vowel-space geometry as an input feature.

\paragraph{MFCC Features.}
We extracted 13 MFCC coefficients together with their first- and second-order temporal derivatives, after which the mean and standard deviation of each coefficient across all audio frames were computed.

\paragraph{Handling Missing or Non-completed Speech Tasks}
Missing speech tasks were encoded using feature-specific placeholders (e.g., 5-second silent recordings for MFCCs, $-1.0$ for nonnegative features, and otherwise, $0.0$ for features where zero denotes the absence of the measured property).

\subsubsection{Modified Stacked Generalization}

To improve interpretability, we propose a modified stacked generalization framework in which each base learner or expert model specializes in a distinct speech feature group, namely, vocal, prosodic, articulatory, and MFCC feature groups.

Each expert was developed using five-fold group-stratified cross-validation. Spanning several machine learning model families, candidate base learners included Lasso, Support Vector Machines (SVMs), Random Forests, and XGBoost, with PR-AUC as the model selection criterion. Student-level predictions were obtained by aggregating task-level predictions using either the mean or median, and class imbalance was addressed by using either balanced inverse frequency or inverse square root class weights. Classification thresholds were similarly tuned using F1 score.

The selected base learners were calibrated using Platt Scaling \citep{Platt1999}, after which their calibrated probabilities were used to train a linear meta-learner. Candidate meta-learners included non-regularized, lasso, ridge, and elastic net logistic regression. When a regularized logistic regression model was selected using PR-AUC as the model selection criterion and F1 score as evaluation criterion, Platt Scaling was applied again to calibrate the final disorder risk scores, where the thresholds were again tuned using F1 score.

\subsubsection{SHAP Value Generation}

To improve interpretability, SHAP values \citep{lundberg2017unifiedapproachinterpretingmodel} were computed for every expert prediction, except MFCC expert predictions, and visualized through the web dashboard.

\subsubsection{Technical Details}

Newly uploaded recordings were automatically processed each day through the complete pipeline, from speaker diarization and classification to SHAP value generation, before updating the web dashboard.

\subsection{Dashboard Development}

To support data-driven decision making by educators and health specialists, we developed a specialist-validated web dashboard comprising three complementary views:

\begin{itemize}
    \item \textbf{Geospatial View.} Displays a heatmap of administrative areas in the Philippines, where darker regions correspond to a higher concentration of students identified as being at risk. 
    
    \item \textbf{Descriptive View.} Provides a drill-down summary for each administrative area, including the top seven regions or schools with the highest number of at-risk students, together with the corresponding age and sex distributions.

    \item \textbf{AI Analysis View.} Presents an interpretable visualization of the AI system's decision-making process, tracing predictions from speaker diarization and classification through the expert models and meta-learner to the final disorder risk score. 
\end{itemize}

Both the Geospatial and Descriptive views include an adjustable risk threshold slider, with a default F1 score tuned threshold, that allows stakeholders to modify the sensitivity of specialist deployment.

\subsection{Preliminary User Experience Survey}

To complement the quantitative evaluation of the AI system, we conducted a paired Likert-scale survey among the test administrators before and after data collection. The survey compared the usability of \textbf{SABAY} against previously used non-AI screening tools across ten dimensions: ease of administration, cost-efficiency, time-efficiency, understandability of instructions, test enjoyability, rapport building, alignment with the target grade level, end-goal alignment, cultural and technological alignment, and sense of fulfillment.

Survey responses were analyzed using a one-tailed Wilcoxon signed-rank test, with the alternative hypothesis favoring \textbf{SABAY} and a significance level of $\alpha = 0.10$.

\section{Results and Discussion}

\subsection{Modified Stacked Generalization Ablation}

\begin{table*}[t]
\centering

\setlength{\tabcolsep}{6pt}

\begin{tabular}{llcccc}
\toprule
\textbf{y} &
\textbf{Feature Group} &
\textbf{Lasso} &
\textbf{SVM} &
\textbf{Random Forest} &
\textbf{XGBoost} \\
\midrule

\multirow{4}{*}{LD}
& Vocal
& 0.75 $\pm$ 0.17
& \textbf{0.75 $\pm$ 0.16}
& 0.74 $\pm$ 0.15
& 0.71 $\pm$ 0.23 \\

& Prosody
& 0.78 $\pm$ 0.22
& 0.79 $\pm$ 0.16
& 0.78 $\pm$ 0.23
& \textbf{0.83 $\pm$ 0.15} \\

& Articulation
& \textbf{0.72 $\pm$ 0.22}
& 0.71 $\pm$ 0.09
& 0.63 $\pm$ 0.13
& 0.62 $\pm$ 0.11 \\

& MFCC
& 0.79 $\pm$ 0.12
& 0.73 $\pm$ 0.11
& \textbf{0.79 $\pm$ 0.20}
& 0.79 $\pm$ 0.12 \\

\midrule

\multirow{4}{*}{CD}
& Vocal
& 0.65 $\pm$ 0.21
& 0.66 $\pm$ 0.23
& 0.67 $\pm$ 0.21
& \textbf{0.71 $\pm$ 0.22} \\

& Prosody
& 0.80 $\pm$ 0.20
& 0.78 $\pm$ 0.20
& 0.76 $\pm$ 0.21
& \textbf{0.81 $\pm$ 0.10} \\

& Articulation
& 0.58 $\pm$ 0.20
& \textbf{0.61 $\pm$ 0.23}
& 0.52 $\pm$ 0.22
& 0.52 $\pm$ 0.14 \\

& MFCC
& 0.68 $\pm$ 0.25
& 0.66 $\pm$ 0.23
& \textbf{0.71 $\pm$ 0.21}
& 0.68 $\pm$ 0.19 \\

\bottomrule
\end{tabular}
\caption{Average validation PR-AUC ($\mu \pm \sigma$) for base learner model selection. The best-performing model for each feature group is shown in bold.}
\label{tab:base_learner_selection}
\end{table*}

\begin{table}[t]
\centering

\footnotesize
\setlength{\tabcolsep}{5pt}

\begin{tabular}{lcccc}
\toprule
\textbf{y} &
\textbf{Logistic} &
\textbf{Lasso} &
\textbf{Ridge} &
\textbf{Elastic Net} \\
\midrule

LD
& 0.74 $\pm$ 0.21
& 0.74 $\pm$ 0.23
& \textbf{0.82 $\pm$ 0.21}
& 0.78 $\pm$ 0.22 \\

CD
& 0.73 $\pm$ 0.13
& 0.81 $\pm$ 0.10
& \textbf{0.87 $\pm$ 0.10}
& 0.84 $\pm$ 0.13 \\

\bottomrule
\end{tabular}
\caption{Average validation PR-AUC ($\mu \pm \sigma$) for meta-learner selection. The best-performing model is shown in bold.}
\label{tab:meta_learner_selection}
\end{table}

Focusing first on LD prediction, Tables \ref{tab:base_learner_selection} and \ref{tab:meta_learner_selection} show that the best-performing base learner was the Prosody Expert (PR-AUC = $0.83 \pm 0.15$), while the proposed stacked model achieved a slightly lower PR-AUC ($0.82 \pm 0.21$). However, despite this marginal reduction in ranking performance, the stacked model attained a more balanced trade-off between precision and recall, resulting in a higher validation F1 score than any individual expert. This suggests that, under the proposed stacking framework, combining complementary domain-specific feature groups can improve overall classification performance without sacrificing interpretability.

This advantage of the proposed framework becomes even more apparent for CD prediction. As shown in Tables \ref{tab:base_learner_selection} and \ref{tab:meta_learner_selection}, the Ridge meta-learner substantially outperformed every individual base learner, achieving the highest PR-AUC while also producing the strongest validation recall and F1 score. These results indicate that the four feature groups capture complementary aspects of speech production and that their combination yields greater predictive performance than any individual representation alone.

To corroborate this observation, we compared the proposed framework against conventional stacking and a single-classifier setup (Table \ref{tab:stacking_comparisons}). The proposed framework achieves the highest LD precision (0.83), the highest CD recall (0.97), the highest CD F1 score (0.82), and matches the single classifier's LD F1 score (0.83). As evidenced by its F1 scores, it is able to find the best trade-off between minimizing false positives and false negatives, which is highly important for a sensitive screening context, where false positives cause unnecessary worry for parents and teachers and false negatives may cause a student to miss early diagnosis and intervention. 

Overall, because each base learner represents a clinically meaningful speech domain, the contribution of each expert to the final risk score can be quantified through its calibrated prediction and corresponding meta-learner coefficient. This allows specialists to identify whether a student's predicted risk is driven primarily by vocal quality, prosody, articulation, or MFCC characteristics, thereby providing explanations that are substantially more actionable than those produced by conventional black-box ensemble models.

\subsection{Speaker Diarization / Classification Ablation}

\begin{table}[t]
\centering
\footnotesize
\begin{tabular}{llccc}
\toprule
\textbf{y} & \textbf{Expert (Best Classifier)} & \textbf{Recall} & \textbf{Precision} & \textbf{F1} \\
\midrule
\multirow{5}{*}{LD}
& Vocal (SVM) & 0.85 & 0.81 & 0.80 \\
& Prosody (XGBoost) & 0.90 & 0.75 & 0.82 \\
& Articulation (Lasso) & \textbf{0.91} & 0.66 & 0.74 \\
& MFCC (Random Forest) & 0.88 & 0.70 & 0.77 \\
& Meta-learner (Ridge) & 0.85 & \textbf{0.83} & \textbf{0.83} \\
\midrule
\multirow{5}{*}{CD}
& Vocal (XGBoost) & 0.92 & 0.64 & 0.74 \\
& Prosody (XGBoost) & 0.95 & 0.69 & 0.79 \\
& Articulation (SVM) & 0.92 & 0.57 & 0.69 \\
& MFCC (Random Forest) & 0.88 & 0.72 & 0.74 \\
& Meta-learner (Ridge) & \textbf{0.97} & \textbf{0.74} & \textbf{0.82} \\
\bottomrule
\end{tabular}
\caption{Performance of the proposed expert models and meta-learner under five-fold cross-validation. The best-performing model across each dimension is shown in bold.}
\label{tab:expert_performance}
\end{table}

\begin{table}[t]
\centering
\footnotesize
\begin{tabular}{llccc}
\toprule
\textbf{y} & \textbf{Setup} & \textbf{Recall} & \textbf{Precision} & \textbf{F1} \\
\midrule
\multirow{3}{*}{LD}
& Proposed Stacking & 0.85 & \textbf{0.83} & \textbf{0.83} \\
& Conventional Stacking & 0.87 & 0.57 & 0.67 \\
& Single Classifier & \textbf{0.93} & 0.77 & \textbf{0.83} \\
\midrule
\multirow{3}{*}{CD}
& Proposed Stacking & \textbf{0.97} & 0.74 & \textbf{0.82} \\
& Single Classifier & 0.70 & \textbf{0.84} & 0.73 \\
& Conventional Stacking & 0.95 & 0.48 & 0.64 \\
\bottomrule
\end{tabular}
\caption{Performance of the proposed stacked generalization, conventional stacking, and single classifier setup under five-fold cross-validation. The best-performing model across each dimension is shown in bold.}
\label{tab:stacking_comparisons}
\end{table}

\begin{table}[t]
\centering
\footnotesize
\setlength{\tabcolsep}{5pt}

\begin{tabular}{llccc}
\toprule
\textbf{Speaker} &
\textbf{Speaker} &
\multirow{2}{*}{\textbf{Recall}} &
\multirow{2}{*}{\textbf{Precision}} &
\multirow{2}{*}{\textbf{F1}} \\
\textbf{Diarization} & \textbf{Classification} & & & \\
\midrule

XGBoost
& XGBoost
& 0.748
& 0.773
& 0.761 \\

MarbleNet
& MarbleNet
& \textbf{0.907}
& 0.864
& \textbf{0.885} \\

\multirow{2}{*}{PyAnnote}
& VoxCeleb +
& \multirow{2}{*}{0.844}
& \multirow{2}{*}{0.863}
& \multirow{2}{*}{0.853} \\
& FAISS & & & \\

\multirow{2}{*}{Sortformer}
& VoxCeleb +
& \multirow{2}{*}{0.847}
& \multirow{2}{*}{0.927}
& \multirow{2}{*}{\textbf{0.885}} \\
& FAISS & & & \\

Sortformer
& Wav2Vec2
& 0.845
& \textbf{0.932}
& \textbf{0.885} \\

\bottomrule
\end{tabular}
\caption{Performance comparison of the evaluated speaker diarization and speaker classification pipelines. The best-performing model across each dimension is shown in bold.}
\label{tab:speaker_models}

\end{table}

As shown in Table~\ref{tab:speaker_models}, all evaluated deep learning-based pipelines substantially outperformed the XGBoost baseline, improving the F1 score from 0.761 to 0.885. While MarbleNet achieved the highest recall (0.907), both Sortformer-based pipelines attained considerably higher precision, with the Sortformer--Wav2Vec2 pipeline achieving the highest precision overall (0.932) while maintaining the same F1 score (0.885) as MarbleNet.

The observed trade-off can be attributed to the underlying pipeline architectures. MarbleNet jointly performs speaker segmentation and classification in an end-to-end manner, allowing it to recover more student speech segments and consequently achieve higher recall. In contrast, the Sortformer pipelines adopt a two-stage approach by first performing speaker diarization and subsequently classifying each segmented speaker. Although this introduces error propagation between stages and slightly reduces recall, it enables each component to specialize in its respective task, resulting in more accurate speaker assignments and substantially higher precision.

For the downstream developmental disorder screening task, higher precision is preferable because acoustic features are extracted exclusively from student speech. Incorrectly retaining teacher utterances contaminates the extracted vocal, prosodic, articulation, and MFCC features, potentially degrading the performance of the subsequent disorder classification models. Consequently, the Sortformer--Wav2Vec2 pipeline was selected due to its superior precision while preserving competitive overall performance.

\subsection{Automatic Speech Recognition Ablation}

\begin{table}[t]
\centering

\footnotesize
\setlength{\tabcolsep}{5pt}

\begin{tabular}{llcc}
\toprule
\textbf{Family} & \textbf{Model} & \textbf{CER} & \textbf{WER} \\
\midrule
Whisper & large-v3 & \textbf{0.246 $\pm$ 0.017} & 0.560 $\pm$ 0.036 \\
Whisper & large-v2 & 0.250 $\pm$ 0.013 & 0.561 $\pm$ 0.028 \\
Whisper & large & 0.251 $\pm$ 0.013 & 0.563 $\pm$ 0.045 \\
Whisper & large-v3-turbo & 0.247 $\pm$ 0.007 & 0.556 $\pm$ 0.060 \\
Whisper & medium & 0.247 $\pm$ 0.011 & 0.531 $\pm$ 0.042 \\
Whisper & small & 0.265 $\pm$ 0.015 & 0.572 $\pm$ 0.050 \\
Whisper & base & 0.331 $\pm$ 0.023 & 0.688 $\pm$ 0.038 \\
Whisper & tiny & 0.345 $\pm$ 0.028 & 0.715 $\pm$ 0.065 \\
MMS & mms-1b-l1107 & 0.298 $\pm$ 0.013 & 0.727 $\pm$ 0.032 \\
MMS & mms-1b-all & 0.293 $\pm$ 0.007 & 0.706 $\pm$ 0.038 \\
MMS & mms-1b-fl102 & 0.295 $\pm$ 0.015 & 0.727 $\pm$ 0.044 \\
NCSpeech & fastconformer & 0.698 $\pm$ 0.024 & 0.929 $\pm$ 0.035 \\
\multirow{2}{*}{Wav2Vec2} & filipino- & \multirow{2}{*}{0.359 $\pm$ 0.016} & \multirow{2}{*}{0.785 $\pm$ 0.039} \\
 & xls-r-300m & & \\
\bottomrule
\end{tabular}
\caption{Automatic speech recognition (ASR) model comparison using character error rate (CER) and word error rate (WER). Values are reported as mean $\pm$ standard deviation. The best-performing model is shown in bold.}
\label{tab:asr_ablation}
\end{table}

As shown in Table~\ref{tab:asr_ablation}, Whisper's \texttt{large-v3} achieved the lowest character error rate (CER) among all evaluated automatic speech recognition (ASR) models and was therefore selected for the articulation feature extraction pipeline. Interestingly, despite NCSpeech and Wav2Vec2 being developed specifically for Filipino speech, both were consistently outperformed by Whisper, a multilingual ASR model trained on large-scale multilingual speech corpora. This suggests that large-scale multilingual pretraining can generalize effectively to developmental speech, even when compared with language-specific ASR models.

One possible explanation lies in the architectural differences among the evaluated models. Unlike Wav2Vec2 and MMS, which learn acoustic representations directly from the waveform, Whisper employs a fixed log-Mel spectrogram frontend followed by large-scale sequence-to-sequence Transformer pretraining \citep{radford2022robustspeechrecognitionlargescale}. The combination of robust pretrained acoustic representations and access to diverse phonemes due to its multilingual supervision likely contributes to Whisper's superior transcription performance on the relatively small and specialized speech dataset used in this study. In contrast, Wav2Vec2 and MMS primarily rely on self-supervised representation learning, while NCSpeech employs a supervised Conformer-based architecture, both of which may require larger amounts of task-specific data to achieve comparable performance \citep{gulati2020conformerconvolutionaugmentedtransformerspeech, rekesh2023fastconformerlinearlyscalable, baevski2020wav2vec20frameworkselfsupervised}.

Accurate transcription is particularly important in the proposed framework because one articulation feature, Levenshtein distance, is derived directly from the ASR output. Consequently, reducing transcription errors improves the reliability of the downstream articulation feature and, ultimately, the developmental disorder screening model. These findings suggest that Whisper is a suitable ASR backbone for developmental speech screening applications involving relatively small, specialized datasets, and it was therefore adopted for all subsequent experiments.

\subsection{Preliminary User Experience Survey Analysis}

\begin{table}[t]
\centering
\footnotesize
\begin{tabular}{lcc}
\toprule
\textbf{Dimension} & $\mathbf{W}$ & $\mathbf{p}$ \\
\midrule
Ease of Administration & 1.5 & \textbf{0.0938} \\
Cost-efficiency & 1.0 & 0.1250 \\
Time-efficiency & 1.5 & \textbf{0.0938} \\
Understandability of Instructions & 12.5 & 0.9688 \\
Enjoyability of Test & 6.0 & 0.4375 \\
Rapport-building & 1.5 & 0.3750 \\
Alignment with Grade Demographic & 7.5 & 0.8750 \\
End Goal Alignment & 0.0 & \textbf{0.0625} \\
Cultural and Technological Alignment & 4.0 & 0.2500 \\
Sense of Fulfillment & 0.0 & \textbf{0.0625} \\
\bottomrule
\end{tabular}
\caption{Wilcoxon Signed-Rank Test Results. Statistically significant p-values are shown in bold.}
\label{tab:wilcoxon_results}
\end{table}

As shown in Table~\ref{tab:wilcoxon_results}, using a significance level of $\alpha=0.10$, test administrators rated \textbf{SABAY} significantly higher than previously used non-AI screening tools in ease of administration ($W=1.5$, $p=0.0938$), time-efficiency ($W=1.5$, $p=0.0938$), end goal alignment ($W=0.0$, $p=0.0625$), and sense of fulfillment ($W=0.0$, $p=0.0625$). These results suggest that \textbf{SABAY} reduces the administrative burden associated with developmental health screening while providing a workflow that administrators perceive as more aligned with the intended screening objectives. The improvement in sense of fulfillment further indicates a more positive user experience when administering the screening process. Complementing these results are an average time of 14.53 minutes to finish one SABAY screening, in comparison to the 45 minutes and 2 hours from existing screening tools such as ECCD Checklist and MFAT \citep{LlegoECDChecklist, LlegoMFAT}.

Although no statistically significant differences were observed for the remaining survey dimensions, the overall findings suggest that AI-assisted screening systems should be evaluated not only by predictive performance but also by their usability and acceptance among end users. Given the small sample size of test administrators ($n=5$), these findings should be interpreted as preliminary evidence and validated in larger-scale deployment studies.

\subsection{Data Annotation Soft-Gamma Score}

The two annotators achieved a soft-gamma agreement score of 0.78, indicating moderate agreement according to the interpretation guidelines of \citet{McHugh2012}. This level of agreement suggests that the annotated speech segments are sufficiently reliable for subsequent AI model development.

\section{Conclusion}

We presented \textbf{SABAY}, an end-to-end AI-assisted developmental health screening system co-developed with developmental health specialists to support the early identification of learning and communication disorders. By organizing clinically meaningful speech features into domain-specific experts and training a modified stacked generalization framework over these feature groups, \textbf{SABAY} achieves both improved interpretability and strong predictive performance while providing transparent explanations of its risk assessments through an interactive dashboard.

Beyond predictive performance, the preliminary user study suggests that \textbf{SABAY} improves the ease and efficiency of administering developmental health screening, highlighting the importance of considering both model performance and end-user adoption when designing AI systems for social impact.

As larger developmental health datasets become available, future work will investigate incorporating more expressive deep learning architectures while preserving the interpretability afforded by the proposed expert-based stacking framework. Such extensions may further improve screening performance while maintaining the transparency required for deployment in educational and clinical settings.

\section*{Acknowledgments}
The authors extend their sincere gratitude to Dr. Jocelyn Eusebio, Dr. Josefina Medina, Dr. Dessa Baleros, and the Philippine Association of Speech-Language Pathologists, for their consultative guidance on the AI system. The authors also extend their appreciation to SEAMEO Innotech and the Department of Education, specifically to the Bureau of Learning Delivery -- Student Inclusion Division (BLD-SID), the Office of the Undersecretary for Philippine Qualifications Framework Secretariat, Planning Service, and Education Center for AI Research (OUPPE), and Usec. Rafaelita Aldaba, for their invaluable administrative support for the project.

\bibliography{arxiv_appendix_2}


\section{A. Data Collection}

\subsection{A.1 School Selection}

To identify candidate schools for data collection, we developed a scoring framework that prioritizes schools with a large number of students exhibiting learning and communication disorders or difficulties while encouraging a more balanced sex distribution among these students.

The Disorder Maximization Score (DMS) of a school \(s\) is defined as
\begin{equation}
    DMS_{s} = \sum_{d \in D} w_{d}^{DMS}\frac{n_d}{\max(N_d)},
\end{equation}

where \(D\) denotes the set of disorders and difficulties of interest, \(n_d\) is the number of first-grade students with disorder or difficulty \(d\) in school \(s\), and \(\max(N_d)\) denotes the maximum number of students with disorder or difficulty \(d\) across all candidate schools.

To promote a more balanced sex distribution, we additionally computed the Gender Distribution Augmentation Score (GDAS):
\begin{equation}
    GDAS_{s} = \sum_{d \in D} w_d^{GDAS}
    \left(
    1 -
    \left|
    \frac{n_d^{male} - n_d^{female}}{n_d}
    \right|
    \right),
\end{equation}

where \(w_d^{GDAS}\) denotes the gender-augmentation weight associated with disorder or difficulty \(d\), while \(n_d^{male}\) and \(n_d^{female}\) represent the number of male and female students with disorder or difficulty \(d\), respectively.

The final school-selection score, denoted by GDA--DMS, is computed as
\begin{equation}
    GDA\text{-}DMS_{s} = DMS_{s} + GDAS_{s}.
\end{equation}

The DMS prioritizes schools with larger numbers of students exhibiting learning and communication disorders or difficulties, while the GDAS encourages a more balanced sex distribution among these students, thereby reducing the risk of gender-related bias in the resulting models. The combined GDA--DMS score balances both objectives during school selection.

The weights used in the scoring procedure were determined in consultation with developmental and allied health specialists. Disorders were assigned larger weights than difficulties to prioritize students who may require more immediate specialist intervention, while smaller weights were assigned to the gender-adjustment term to ensure that sex balance complemented, rather than dominated, the school-selection process. Tables \ref{tab:DMS_weights} and \ref{tab:GDAS_weights} summarize the weights used in the calculation of DMS and GDAS, respectively.

\begin{table}[h]
\centering
\footnotesize

\begin{tabular}{lc}
\toprule
\textbf{Disorder or Difficulty} & \textbf{Weight ($w_d^{DMS}$)} \\
\midrule
Learning Disorder & 0.26 \\
Learning Difficulty & 0.09 \\
Communication Disorder & 0.26 \\
Communication Difficulty & 0.09 \\
\bottomrule
\end{tabular}
\caption{Weights ($w_d^{DMS}$) used in calculating DMS.}
\label{tab:DMS_weights}

\end{table}

\begin{table}[h]
\centering

\footnotesize

\begin{tabular}{lc}
\toprule
\textbf{Disorder or Difficulty} & \textbf{Weight ($w_d^{GDAS}$)} \\
\midrule
Learning Disorder & 0.09 \\
Learning Difficulty & 0.06 \\
Communication Disorder & 0.09 \\
Communication Difficulty & 0.06 \\
\bottomrule
\end{tabular}
\caption{Weights ($w_d^{GDAS}$) used in calculating GDAS.}
\label{tab:GDAS_weights}

\end{table}

The National Capital Region (NCR) was selected for data collection because it hosts students originating from diverse regions of the country, resulting in a heterogeneous participant population. Furthermore, first-grade enrollment statistics were used in the school-selection process because the study was conducted during the following academic year, when the recruited students would already be in Grade 2.

Finally, following the recommendation of our specialists, Grade 2 students were selected as the target population because they have already received a greater amount of formal language instruction than kindergarten or Grade 1 students, thereby reducing the likelihood that the model would capture differences arising primarily from limited educational exposure rather than developmental disorders or difficulties.

\subsection{A.2 Participant Recruitment}

After selecting the schools, we employed purposive sampling using the following inclusion criteria:

\begin{itemize}
    \item Enrolled as a Grade 2 student in a public elementary school;
    \item Able to sufficiently see, hear, and speak to complete the speech tasks.
\end{itemize}

For each school, school administrators were instructed to recruit at most 50 participants while attempting to obtain a diverse distribution of disorders and difficulties and, where feasible, a balanced sex distribution. Recruitment was conducted over a two-week period, after which a total of 81 participants were recruited across the selected schools.

Table \ref{tab:participant_characteristics_appendix} summarizes the characteristics of the recruited participants. Although age and sex were recorded as descriptive variables, they were not incorporated into the predictive models. The mild class imbalance observed for both learning and communication disorders was addressed through inverse class weighting during model training.

\begin{table}[h]
\centering
\footnotesize
\begin{tabular}{llc}
\toprule
\multirow{2}{*}{\textbf{Variable}} & \multirow{2}{*}{\textbf{Level}} & \textbf{Total Sample} \\
& & \textbf{($n=81$)} \\
\midrule

\multirow{2}{*}{L. Disorder/Difficulty}
& With & 45 (55.56\%) \\
& Without & 36 (44.44\%) \\

\midrule

\multirow{2}{*}{C. Disorder/Difficulty}
& With & 46 (56.79\%) \\
& Without & 35 (43.21\%) \\

\midrule

\multirow{2}{*}{Sex}
& Male & 59 (72.84\%) \\
& Female & 22 (27.16\%) \\

\midrule

Age (years)
& Mean $\pm$ SD & 7.57 $\pm$ 0.89 \\

\bottomrule
\end{tabular}
\caption{Participant characteristics ($n=81$).}
\label{tab:participant_characteristics_appendix}
\end{table}

\subsection{A.3 Ethics and Informed Consent}

Because all participants were minors, informed consent was obtained from their parents or legal guardians prior to participation in the study. Before consent was acquired, school administrators explained the objectives, procedures, potential benefits, and data-collection process of the study to the parents.

Consent forms in both English and Filipino were given to the participants' parents or guardians. To safeguard participant autonomy, withdrawal forms were also prepared, allowing parents or legal guardians to withdraw their child's participation before, during, or after data collection.

For consistency with terminology commonly understood by parents and school personnel, the consent forms used simplified language. In particular, \emph{learning disability} was used to refer to learning disorders, while \emph{speech/language disorder} was used to refer to communication disorders. Similarly, \emph{difficulty in remembering, concentrating, paying attention, and understanding} and \emph{difficulty applying knowledge} was used to refer to learning difficulties, whereas \emph{difficulty communicating} referred to communication difficulties.

In addition to the consent and withdrawal forms, users of the \textbf{SABAY} mobile and desktop applications were presented with a privacy notice every time the application was opened. The privacy notice informed users about the collection, storage, and processing of participant data.

\subsection{A.4 Instrument Development}

Following consultations with developmental and allied health specialists, the data-collection instrument was designed around four speech tasks:

\begin{itemize}
    \item \textbf{Spontaneous Vocalization.} This task was designed to capture natural speech production and vocal characteristics, as students are allowed to respond freely using their own words.

    \item \textbf{Picture Naming.} This task was designed to familiarize students with the application while assessing their ability to recognize and verbally identify visual stimuli.

    \item \textbf{Word Dictation.} This task was designed to assess lexical decoding and pronunciation using familiar Filipino words.

    \item \textbf{Nonsense Word Dictation.} This task was designed to evaluate phonological decoding using unfamiliar vowel--consonant--vowel (VCV) syllables.\footnote{Children with dyslexia often exhibit greater difficulty decoding unfamiliar words than familiar vocabulary \citep{Huneety2023}.}
\end{itemize}

The content of the instrument was derived from the Philippine Informal Reading Inventory (PHIL-IRI), a graded reading inventory used to assess the reading proficiency of Filipino students \citep{Llego2018}. Following recommendations from our specialist collaborators, candidate passages from the PHIL-IRI were evaluated according to three criteria:

\begin{enumerate}
    \item phoneme coverage;
    \item vowel-combination diversity; and
    \item suitability for Grade 2 learners.
\end{enumerate}

\subsubsection{Phoneme Coverage Analysis}

To quantify the phonetic richness of each passage, we conducted a unique phoneme count analysis using \texttt{Epitran} \citep{Mortensen-et-al:2018}. Each word in every candidate passage was converted into its phonemic representation, after which the number of unique phonemes was computed.

Table \ref{tab:unique_phoneme_count_analysis} summarizes the results.

\begin{table}[h]
\centering
\footnotesize

\begin{tabular}{lc}
\toprule
\textbf{Passage Name} & \textbf{Unique Phoneme Count} \\
\midrule
Ang Mangga & 21 \\
Dilis at Pating & 20 \\
Ibon ni Islaw & 20 \\
Laging Handa & \textbf{22} \\
Matalinong Bulate & 21 \\
Nilo & 21 \\
Punong Narra & 21 \\
Si Mila & 21 \\
\bottomrule
\end{tabular}
\caption{Unique phoneme count analysis. The passage with the highest phoneme count is highlighted in bold.}
\label{tab:unique_phoneme_count_analysis}

\end{table}

Among the candidate passages, \textit{Laging Handa} exhibited the highest phoneme diversity, containing twenty-two unique phonemes.

To further characterize the passages, we identified the phonemes absent from each one. This analysis allowed us to determine whether supplementary stimuli would be necessary to cover sounds that are uncommon or absent in Filipino phonology. The results are shown in Table \ref{tab:missing_phonemes}.

\begin{table}[h]
\centering
\footnotesize

\begin{tabular}{lp{4.5cm}}
\toprule
\textbf{Passage Name} & \textbf{Missing Phonemes} \\
\midrule

Ang Mangga &
/\textteshlig/, /v/, /z/, /\textltailn/, /\textesh/ \\

Dilis at Pating &
/\textteshlig/, /v/, /w/, /z/, /\textltailn/, /\textesh/ \\

Ibon ni Islaw &
/e/, /\textteshlig/, /v/, /z/, /\textltailn/, /\textesh/ \\

Laging Handa &
/\textteshlig/, /v/, /\textltailn/, /\textesh/ \\

Matalinong Bulate &
/\textteshlig/, /v/, /z/, /\textltailn/, /\textesh/ \\

Nilo &
/\textteshlig/, /v/, /z/, /\textltailn/, /\textesh/ \\

Punong Narra &
/\textteshlig/, /v/, /z/, /\textltailn/, /\textesh/ \\

Si Mila &
/e/, /\textteshlig/, /v/, /z/, /\textesh/ \\

\bottomrule
\end{tabular}
\caption{Phonemes not covered by each reading passage.}
\label{tab:missing_phonemes}

\end{table}

Most of the missing phonemes correspond to sounds that are relatively uncommon in Filipino and frequently appear only in loanwords. Interestingly, \textit{Laging Handa} covers the phoneme /z/, which appears in one of the names used in the passage. Together with its broad phoneme coverage, this observation further motivated the selection of \textit{Laging Handa} as the reference passage for the instrument.

\subsubsection{Vowel Combination Analysis}

We additionally analyzed the diversity of vowel combinations present in each candidate passage. The motivation behind this analysis was to identify passages that would expose students to a wider range of phonological patterns. Table \ref{tab:unique_vowel_combination_analysis} presents the results.

\begin{table}[h]
\centering
\footnotesize

\begin{tabular}{lc}
\toprule
\textbf{Passage Name} & \textbf{Unique Vowel Combinations} \\
\midrule
Ang Mangga & 12 \\
Dilis at Pating & 13 \\
Ibon ni Islaw & 10 \\
Laging Handa & 14 \\
Matalinong Bulate & 17 \\
Nilo & 17 \\
Punong Narra & 16 \\
Si Mila & 12 \\
\bottomrule
\end{tabular}
\caption{Unique vowel-combination analysis.}
\label{tab:unique_vowel_combination_analysis}

\end{table}

Although \textit{Laging Handa} exhibited fewer vowel combinations than \textit{Matalinong Bulate}, \textit{Nilo}, and \textit{Punong Narra}, it was ultimately selected because it balanced phoneme coverage, vowel diversity, and narrative suitability for the target age group.

\subsubsection{Task Design}

\textit{Laging Handa} is a short passage centered on a scout camping activity. Inspired by this narrative, the instrument casts the student as the protagonist in a story entitled \textit{Batang IsKAWt} (YOUng Scout)---with emphasis on \textit{IKAW} or YOU, referring to the student---where the protagonist interacts with different school characters, including the librarian, the school janitor, the school principal, and the scout leader, to complete the speech tasks.

During iterative validation with specialists, a \textit{bulkan} (volcano) image was initially included as one of the picture-naming stimuli. However, it was subsequently replaced with a \textit{langgam} (ant) image because participants found the former image to be ambiguous, which could hinder accurate naming and pronunciation.

Following multiple rounds of refinement and specialist consultation, the instrument was finalized and incorporated into both the mobile and desktop versions of the \textbf{SABAY} application.

\subsection{A.5 Application Development}

The \textbf{SABAY} application was developed through an iterative design process involving wireframing, storyboard creation, and consultations with developmental and allied health specialists. The goal was to create an intuitive screening platform that minimizes administrator burden while maintaining student engagement throughout the screening procedure.

The application follows a five-stage workflow:

\begin{enumerate}
    \item \textbf{Student Information Fill-up.} The test administrator records the participant's demographic information.
    
    \item \textbf{Task Prompt and Narrative.} The student is introduced to the task through a story-driven interface that provides instructions and contextualizes each speech activity.
    
    \item \textbf{Speech Recording.} The student's responses are recorded through the application's built-in recording interface.
    
    \item \textbf{Visual Reward.} Upon completing each task, the student receives an in-game reward to maintain engagement and motivation.
    
    \item \textbf{Summary.} After all tasks have been completed, the application displays a summary of the collected recordings.
\end{enumerate}

To improve engagement among young learners, the application adopts a visual-novel-inspired design. The narrative follows the student as the protagonist, who interacts with different school characters while completing the screening tasks. Dialogue boxes, character sprites, and story segments are used to guide students throughout the screening process.

The protagonist's appearance dynamically adapts to the sex specified during participant registration. Specifically, the application displays a male protagonist sprite for male participants and a female protagonist sprite for female participants.

During the speech-recording stage, students are allowed to repeat recordings in cases of recording failure or accidental interruptions. Furthermore, students may skip tasks if they are unable to provide a response, allowing the screening process to proceed without forcing participation.

To encourage participation and reduce fatigue, the application incorporates gamification elements, including narrative progression and visual rewards that are unlocked after completing each speech task.

\textbf{SABAY} was implemented for both mobile and desktop platforms to accommodate different deployment settings. The mobile application was developed using React Native, while the desktop application was developed using Godot.

Following iterative validation with specialists and pilot users, the final application design was deployed for large-scale data collection in participating schools.

\subsection{A.6 Data Security}

Given the sensitive nature of children's demographic information and speech recordings, \textbf{SABAY} was designed with multiple security mechanisms to protect participant data during transmission and storage.

\textbf{SABAY} employs a hybrid encryption scheme in which AES-256-CBC is used to encrypt files, while RSA-OAEP with SHA-256 is used to encrypt the corresponding AES keys. JSON metadata and audio recordings are encrypted before transmission and storage to preserve data confidentiality.

Specifically, participant metadata, such as demographic information and screening responses, are serialized into JSON files before encryption. Audio recordings are first encoded into a platform-independent format and are subsequently encrypted using the same encryption pipeline. The encrypted AES key is stored alongside the encrypted payload, allowing only authorized parties possessing the corresponding RSA private key to decrypt the data.

Data transmission between the client applications and the backend server occurs exclusively over secure channels. Moreover, encryption and decryption operations are performed automatically by the application and remain transparent to end users, thereby minimizing the risk of human error during data collection.

To further promote transparency, both the mobile and desktop applications present users with the privacy notice whenever the application is launched. The notice informs users that participant information and audio recordings are collected and securely stored for research and screening purposes.

Finally, access to collected data is restricted to authorized members of the research team. Decrypted recordings and metadata are used solely for data processing, model development, and screening-related analyses. Furthermore, GPS coordinates, device identifiers, and IP addresses are not collected and stored.

\section{B. Data Annotation}

\subsection{B.1 Annotation Protocol}

We used Label Studio to annotate the students' audio recordings. Three annotation tasks were performed: speaker segmentation, speaker labeling, and transcription.

For speaker segmentation and speaker labeling, the dataset was divided equally between two annotators, such that each annotator was responsible for one half of the recordings. Transcription, on the other hand, was performed entirely by a single annotator.

For speaker segmentation, annotators were instructed to segment all utterances produced by the student, regardless of whether the utterance corresponded to the target word or phrase of the task. In the picture-naming task, responses in either Filipino or English were considered valid and were therefore segmented identically.

The annotators followed the guidelines below:

\begin{itemize}
    \item Segment all student utterances, regardless of correctness.
    \item Exclude breaths (e.g., /h/) and other non-speech sounds.
    \item Leave a small temporal margin before and after each segmented utterance.
    \item Merge utterances separated only by short pauses into a single segment.
    \item Separate utterances separated by sufficiently long pauses into distinct segments.
\end{itemize}

Following segmentation, each segment was assigned one of two labels: \textit{student} or \textit{teacher}.

For transcription, existing words were transcribed orthographically, whereas nonsense words and unintelligible utterances were transcribed phonetically.

\subsection{B.2 Soft-Gamma Agreement}

Inter-annotator agreement was evaluated only for the speaker-segmentation and speaker-labeling tasks, as these annotations were independently performed by two annotators. To estimate agreement, we randomly sampled 50 recordings from each annotator's original assignment, yielding a total of 100 unique recordings. These recordings were then independently re-annotated by the other annotator.

We used the \texttt{pygamma-agreement} package \citep{Titeux2021} to compute the soft-gamma agreement scores. In the following paragraphs, we briefly discuss the formulation of gamma agreement \citep{mathet-etal-2015-unified}, justify its use over Cohen's $\kappa$, Krippendorff's $\alpha$, and Krippendorff's $\alpha_U$, and explain the motivation for adopting its soft variant.

For gamma agreement, one considers a continuum $t$ annotated by a set of annotators,
\begin{equation}
    \mathcal{A} = \{a_1, \ldots, a_n\},
\end{equation}
where each annotator identifies a set of units. A unit $u$ is characterized by
\begin{itemize}
    \item its category, $\mathrm{cat}(u)$,
    \item its start position, $\mathrm{start}(u)$, and
    \item its end position, $\mathrm{end}(u)$.
\end{itemize}

Two units are considered identical if they share the same category and identical boundaries:
\begin{equation}
u=v
\iff
\begin{cases}
\mathrm{cat}(u)=\mathrm{cat}(v),\\
\mathrm{start}(u)=\mathrm{start}(v),\\
\mathrm{end}(u)=\mathrm{end}(v).
\end{cases}
\end{equation}

Rather than treating agreement as exact matching, gamma agreement introduces a dissimilarity function
\begin{equation}
d:\mathcal{U}\times\mathcal{U}\rightarrow\mathbb{R}_{\ge0},
\end{equation}
which quantifies the disagreement between two annotated units. Gamma agreement models two sources of disagreement:

\begin{itemize}
    \item \textbf{Positional dissimilarity} ($d_{\text{pos}}$), which captures disagreement in segment boundaries;

    \item \textbf{Categorical dissimilarity} ($d_{\text{cat}}$), which captures disagreement in the assigned labels.
\end{itemize}

These dissimilarities are combined as
\begin{equation}
d_{\text{comb}}(u,v)
=
\alpha d_{\text{pos}}(u,v)
+
\beta d_{\text{cat}}(u,v),
\end{equation}
where $\alpha$ and $\beta$ determine the relative importance of unitization and categorization, respectively.

In our experiments, we set $\alpha = 0.75$ and $\beta = 0.25$, placing greater emphasis on speaker segmentation than speaker labeling. This choice was motivated by the fact that accurate speaker boundaries are more critical for downstream speaker-diarization training than speaker labels alone. Furthermore, the empty-unit penalty was fixed at $\Delta_{\varnothing} = 1$ which corresponds to the penalty assigned when an annotated unit has no matching counterpart.

Given an alignment between annotators, the disorder of a unitary alignment is computed as the average pairwise dissimilarity between aligned units. The overall disorder of an annotation is then obtained by averaging the disorders of all unitary alignments and normalizing by the mean number of annotated units per annotator.

Finally, the gamma agreement score is defined as
\begin{equation}
\gamma
=
1-
\frac{\delta(s)}
{\delta_e(c)},
\end{equation}

where $\delta(s)$ denotes the observed disorder and $\delta_e(c)$ denotes the expected disorder under chance. Higher values of $\gamma$ indicate stronger agreement, with $\gamma = 1$ corresponding to perfect agreement.

Expected disorder is estimated by generating random synthetic annotations from the original annotation set and computing the expected disagreement between them.

We selected gamma agreement over alternative agreement measures for the following reasons:

\begin{itemize}

    \item \textbf{Cohen's $\kappa$.} Cohen's $\kappa$ assumes predefined annotation units and is designed primarily for categorization tasks involving two annotators. In contrast, our task involves both unitization and categorization \citep{mathet-etal-2015-unified}.

    \item \textbf{Krippendorff's $\alpha$.} While Krippendorff's $\alpha$ can accommodate multiple annotators, it assumes predefined units and cannot jointly model segmentation and categorization disagreements \citep{mathet-etal-2015-unified}.

    \item \textbf{Krippendorff's $\alpha_U$.} Although Krippendorff's $\alpha_U$ supports both unitization and categorization, it cannot freely accommodate overlapping units, unlike gamma agreement \citep{mathet-etal-2015-unified}.

\end{itemize}

Lastly, we adopted the soft variant of gamma agreement because annotators may disagree on whether utterances separated by short pauses should be merged into a single segment or split into multiple segments. For example, one annotator may treat two neighboring utterances as a single segment, whereas another annotator may separate them into distinct segments. Soft gamma accommodates such disagreements by allowing correspondences between compact and highly separated units, thereby providing a more faithful estimate of the underlying annotation disagreement \citep{Titeux2021}.

\section{C. AI Model System}

\subsection{C.1 Data Split Preparation}

The dataset was prepared using \texttt{Pandas}, where learning disorders and learning difficulties were aggregated into a single binary label corresponding to learning disorder or difficulty (LD), while communication disorders and communication difficulties were aggregated into a separate binary label corresponding to communication disorder or difficulty (CD).

For each prediction task, the dataset was partitioned into five train--validation splits using \texttt{Scikit-Learn}'s Stratified Group K-Fold cross-validation procedure. Formally, the dataset was divided into
\begin{equation}
\left\{
\left(
D_{\mathrm{train}}^{(i)},
D_{\mathrm{val}}^{(i)}
\right)
\right\}_{i=1}^{5},
\end{equation}

where \(D_{\mathrm{train}}^{(i)}\) and \(D_{\mathrm{val}}^{(i)}\) denote the training and validation sets for fold \(i\), respectively.

The split was stratified according to the presence or absence of the corresponding disorder or difficulty to preserve the class distribution across folds. Furthermore, grouping was performed at the student level to ensure that recordings from the same participant could not appear simultaneously in both the training and validation sets, thereby preventing data leakage and overly optimistic performance estimates.

Separate cross-validation splits were constructed for the LD and CD prediction tasks.

Lastly, to calibrate the meta-learner, \texttt{Scikit-Learn}'s Leave-One-Out was employed. In each iteration, a single sample was held out for calibration while the remaining samples were used for training. This procedure ensured that every prediction was generated from a model that had not previously seen the corresponding sample. Afterwards, the five validation folds from the five-fold cross validation scheme were used to evaluate the calibrated meta-learner, thereby providing an unbiased estimate of the calibrated meta-learner's performance.

\subsection{C.2 Speaker Diarization and Classification}

\subsubsection{C.2.1 Data Wrangling}

For the speaker diarization and speaker classification experiments, several intermediate files were generated from the Label Studio annotations and the corresponding audio recordings. For PyAnnote, LST, RTTM, UEM, and YAML files were created to specify the audio file paths, speaker annotations, evaluation regions, and experiment configurations, respectively. For Sortformer, NeMo-compatible manifest files were generated, incorporating the audio metadata, speaker annotations, and the corresponding RTTM files.

For the XGBoost experiments, \texttt{Librosa} was used to extract Mel-frequency cepstral coefficients (MFCCs) from the audio recordings. Audio recordings were first resampled to \(16\,000\) Hz and preprocessed using \texttt{noisereduce} and \texttt{pyloudnorm} to reduce environmental noise and normalize loudness across recordings. Feature extraction was performed using a frame size of \(20\) ms, a hop length of \(10\) ms, and \(12\) MFCC coefficients.

To capture temporal context, the first- and second-order derivatives of the MFCC coefficients were computed using a width of \(5\). For each frame \(t\), the feature vector was constructed by concatenating the features from the neighboring frames:
\begin{equation}
\mathbf{x}_t =
[\mathbf{f}_{t-2},
\mathbf{f}_{t-1},
\mathbf{f}_t,
\mathbf{f}_{t+1},
\mathbf{f}_{t+2}],
\end{equation}
where \(\mathbf{f}_t\) denotes the MFCC coefficients and their corresponding derivatives extracted from frame \(t\).

For MarbleNet, the train--validation partitions generated in Section~C.1 were fixed and stored as JSON artifacts to ensure consistent data assignment across experiments. NeMo-compatible JSONL manifests were then created by pairing each audio recording with its duration and corresponding frame-level label sequence.

The speaker diarization and classification task was formulated as a three-class frame-level classification problem, where each frame was assigned one of three labels:
\begin{equation}
y_t =
\begin{cases}
\text{student}, & \text{if frame } t \text{ overlaps a student segment}, \\
\text{teacher}, & \text{if frame } t \text{ overlaps a teacher segment}, \\
\text{silence}, & \text{otherwise}.
\end{cases}
\end{equation}

\subsubsection{C.2.2 Model Settings and Hyperparameter Grid}

For XGBoost, the objective function was set to \texttt{multi:softprob}, while the evaluation metric was set to \texttt{auc\_pr}. All remaining settings were left at their default values.

For PyAnnote, the segmentation module used a fixed \texttt{min\_duration\_off} value of \(0.0\). Other default model settings were retained.

For Sortformer, the default model settings were retained. For MarbleNet, the number of training epochs was fixed at \(50\), while gradient accumulation was set to \(2\).

For Wav2Vec2, all settings were left at their default values except for the batch size, which was fixed at \(32\), and the number of epochs, which was fixed at \(5\). Similarly, all FAISS settings not explicitly included in the hyperparameter grid were left unchanged.

For XGBoost, a median filter was applied to the predicted frame probabilities to reduce short-term prediction noise. Given a kernel size of \(2k+1\), the smoothed probability at frame \(t\) is computed as
\begin{equation}
\hat{p}_t
=
\operatorname{median}
\left(
p_{t-k},
\ldots,
p_t,
\ldots,
p_{t+k}
\right),
\end{equation}

where \(p_t\) denotes the predicted probability of frame \(t\). Larger kernel sizes produce smoother predictions but may blur rapid speaker transitions.

Table~\ref{tab:speaker_hyperparameters} presents the hyperparameter grids used in the experiments.

\begin{table*}[t]
\centering
\footnotesize
\setlength{\tabcolsep}{6pt}

\begin{tabular}{lll}
\toprule
\textbf{Component} & \textbf{Model} & \textbf{Hyperparameter Grid} \\
\midrule

\multirow{4}{*}{Speaker Diarization}

& XGBoost &
\begin{tabular}[t]{@{}l@{}}
$n_{\mathrm{estimators}}$: \{300, 600\} \\
Learning rate: \{0.01, 0.1, 0.3\} \\
$\gamma$: \{0, 0.5\} \\
Max depth: \{6, 8\} \\
Subsample: \{0.5, 0.8\} \\
Kernel size: \{0, 21, 31\}
\end{tabular}
\\

& MarbleNet &
\begin{tabular}[t]{@{}l@{}}
Learning rate: \{$10^{-3}$, $5\times10^{-4}$, $10^{-4}$\} \\
Weight decay: \{$10^{-4}$, $10^{-3}$, $10^{-2}$\} \\
Batch size: \{8\}
\end{tabular}
\\

& PyAnnote &
\begin{tabular}[t]{@{}l@{}}
Segmentation model: \{\texttt{powerset}, \texttt{segmentation-3.0}, \texttt{community-1}\} \\[2mm]

Clustering model: \{\texttt{agglomerative}, \texttt{VBx}\} \\[2mm]

Agglomerative clustering: \\
\hspace{3mm} Threshold: \{0.5, 1.0, 1.5\} \\
\hspace{3mm} Method: \{\texttt{average}, \texttt{ward}\} \\
\hspace{3mm} Min cluster size: \{1, 3, 5\} \\[2mm]

VBx clustering: \\
\hspace{3mm} Threshold: \{0.5, 0.65, 0.8\} \\
\hspace{3mm} $F_a$: \{0.05, 0.25, 0.5\} \\
\hspace{3mm} $F_b$: \{0.5, 1.0, 5.0, 10.0\}
\end{tabular}
\\

& Sortformer &
\begin{tabular}[t]{@{}l@{}}
Fine-tuned: \{\texttt{True}, \texttt{False}\} \\
Post-processing: \{\texttt{dihard}, \texttt{default}\}
\end{tabular}
\\

\midrule

\multirow{2}{*}{Speaker Classification}

& FAISS &
\begin{tabular}[t]{@{}l@{}}
Distance metric: \{\texttt{l2}, \texttt{cos}\} \\
$k$: \{2, 5, 8, 15\}
\end{tabular}
\\

& Wav2Vec2 &
\begin{tabular}[t]{@{}l@{}}
Fine-tuned: \{\texttt{True}, \texttt{False}\} \\
Learning rate: \{$10^{-4}$, $3\times10^{-5}$\} \\
Warm-up ratio: \{0.1, 0.2\} \\
Freeze feature extractor: \{\texttt{True}, \texttt{False}\}
\end{tabular}
\\

\bottomrule
\end{tabular}
\caption{Hyperparameter grids for speaker diarization and speaker classification models.}
\label{tab:speaker_hyperparameters}
\end{table*}

\subsubsection{C.2.3 Model Evaluation}

Model evaluation was performed at the frame level using a frame size of \(20\) ms and a hop length of \(10\) ms. Following the annotation protocol described in Section~B.1, each frame was assigned its corresponding speaker label and compared against the predicted label.

Speaker diarization performance was evaluated using precision, recall, and F1 score, while speaker classification performance was additionally evaluated using the Precision--Recall Area Under the Curve (PR--AUC). Precision served as the primary model-selection criterion, while F1 score was used as a secondary criterion.

The evaluation metrics are formally defined as follows:

\begin{itemize}

\item \textbf{Precision.} Precision measures the proportion of predicted positive samples that are actually positive:
\begin{equation}
\text{Precision}
=
\frac{TP}{TP+FP},
\end{equation}

where \(TP\) and \(FP\) denote the numbers of true positives and false positives, respectively.

\item \textbf{Recall.} Recall measures the proportion of actual positive samples that are correctly identified:
\begin{equation}
\text{Recall}
=
\frac{TP}{TP+FN},
\end{equation}

where \(FN\) denotes the number of false negatives.

\item \textbf{F1 Score.} The F1 score is the harmonic mean of precision and recall:
\begin{equation}
F_1
=
\frac{2 \times \text{Precision} \times \text{Recall}}
{\text{Precision} + \text{Recall}}.
\end{equation}

\item \textbf{PR--AUC.} PR--AUC summarizes the trade-off between precision and recall across different classification thresholds:
\begin{equation}
\mathrm{PR\text{-}AUC}
=
\int_0^1 P(R)\,dR,
\end{equation}

where \(P(R)\) denotes precision as a function of recall.

\end{itemize}

Precision was selected as the primary model-selection criterion because downstream speech analysis is more sensitive to false-positive student segments, which may introduce teacher speech into the extracted student features. F1 score served as the secondary selection criterion, to provide a more balanced metric in terms of recall and precision for breaking ties.

\subsubsection{C.2.4 Selected Hyperparameters for Each Pipeline}

Table~\ref{tab:speaker_selected_hyperparameters} presents the selected hyperparameters for each speaker diarization and speaker classification pipeline. The reported hyperparameters correspond to the configurations that achieved the highest validation precision, with F1 score serving as the secondary selection criterion.

\begin{table*}[t]
\centering
\footnotesize
\setlength{\tabcolsep}{6pt}

\begin{tabular}{lll}
\toprule
\textbf{Pipeline} & \textbf{Component} & \textbf{Selected Hyperparameters} \\
\midrule

\multirow{1}{*}{XGBoost}
& XGBoost &
\begin{tabular}[t]{@{}l@{}}
$\gamma = 0$ \\
Kernel size $= 31$ \\
Learning rate $= 0.3$ \\
Max depth $= 6$ \\
$n_{\mathrm{estimators}} = 600$ \\
Subsample $= 0.5$
\end{tabular}
\\

\midrule

\multirow{1}{*}{MarbleNet}
& MarbleNet &
\begin{tabular}[t]{@{}l@{}}
Learning rate $= 10^{-4}$ \\
Weight decay $= 10^{-4}$ \\
Batch size $= 8$
\end{tabular}
\\

\midrule

\multirow{2}{*}{PyAnnote + FAISS}

& PyAnnote &
\begin{tabular}[t]{@{}l@{}}
Segmentation model = segmentation-3.0 \\
Clustering = Agglomerative \\
Method = Ward \\
Threshold $= 0.5$ \\
Min cluster size $= 1$
\end{tabular}
\\

& FAISS &
\begin{tabular}[t]{@{}l@{}}
Distance = cosine \\
$k = 15$
\end{tabular}
\\

\midrule

\multirow{2}{*}{Sortformer + FAISS}

& Sortformer &
\begin{tabular}[t]{@{}l@{}}
Fine-tuned = True \\
Post-processing = dihard
\end{tabular}
\\

& FAISS &
\begin{tabular}[t]{@{}l@{}}
Distance = cosine \\
$k = 15$
\end{tabular}
\\

\midrule

\multirow{2}{*}{Sortformer + Wav2Vec2}

& Sortformer &
\begin{tabular}[t]{@{}l@{}}
Fine-tuned = True \\
Post-processing = dihard
\end{tabular}
\\

& Wav2Vec2 &
\begin{tabular}[t]{@{}l@{}}
Fine-tuned = True \\
Freeze feature extractor = True \\
Learning rate $= 3 \times 10^{-5}$ \\
Warm-up ratio $= 0.1$
\end{tabular}
\\

\bottomrule
\end{tabular}
\caption{Selected hyperparameters for the speaker diarization and speaker classification pipelines.}
\label{tab:speaker_selected_hyperparameters}
\end{table*}

\subsection{C.3. Audio Feature Engineering}

Four groups of audio features were engineered for the proposed feature-specialized stacked generalization framework: vocal, prosodic, articulatory, and Mel-frequency cepstral coefficient (MFCC) features. Each feature group was designed to capture a different aspect of speech production, allowing individual base learners to specialize in clinically meaningful speech domains.

\subsubsection{C.3.1 Vocal Feature Engineering}

Vocal features were designed to characterize voice quality and phonatory stability. The following features were extracted:

\begin{itemize}
    \item \textbf{Local jitter.} Local jitter measures the average absolute difference between consecutive pitch periods, normalized by the average period \citep{BoersmaPraat}. Higher values indicate greater irregularity in vocal fold vibration and may suggest vocal pathology.

    \item \textbf{Local shimmer.} Local shimmer measures the average absolute difference between the amplitudes of consecutive pitch periods, normalized by the average amplitude \citep{BoersmaPraat}. Higher values indicate greater amplitude instability.

    \item \textbf{Harmonic-to-noise ratio (HNR).} HNR measures the ratio between periodic and aperiodic components of the voice signal \citep{BoersmaPraat}. Lower values are generally associated with hoarseness and reduced vocal quality. Both the mean and standard deviation of HNR were computed.
\end{itemize}

All vocal features were extracted using \texttt{Praat} through the \texttt{Parselmouth} Python interface \citep{JADOUL20181}. A pitch range of 75--600 Hz was used to accommodate children's voices, while all remaining parameters followed the default values recommended in the \texttt{Praat} manual. Alternative variants of jitter and shimmer were omitted because of their high correlation with the selected measures.

\subsubsection{C.3.2 Prosodic Feature Engineering}

Prosodic features were designed to characterize the rhythm, timing, loudness, and intonation of speech. The following features were extracted:

\begin{itemize}
    \item \textbf{Number of pauses.} The number of silent intervals between consecutive student speech segments. Larger values may indicate hesitation or increased speech difficulty.

    \item \textbf{Lag time.} The elapsed time between the presentation of the prompt and the onset of the student's speech. Longer lag times may reflect difficulties in lexical retrieval or speech initiation.

    \item \textbf{Total excursion and frequency range.} Pitch contours were constructed by interpolating the voiced portions of the speech signal using a 20-frame window. Total excursion was defined as the difference between the first and last pitch values, while frequency range was defined as the difference between the maximum and minimum pitch values.

    \item \textbf{Fundamental frequency statistics.} The mean and median fundamental frequency ($F_0$) were extracted from each recording. Children's voices are generally expected to fall within the range of approximately 260--280 Hz \citep{Sorenson1989}.

    \item \textbf{Integrated loudness.} Loudness was measured using integrated loudness to reduce the influence of transient amplitude outliers.

    \item \textbf{Amplitude statistics.} The mean and standard deviation of the waveform amplitude were computed to characterize the stability of speech intensity.

    \item \textbf{Total speech duration and true speech duration.} Total speech duration corresponds to the time required to complete the task, excluding the initial lag time, while true speech duration corresponds to the total time of student speech activity.

    \item \textbf{Segment Density.} This refers to the number of student speech segments normalized by the true speech duration:
    \begin{equation}
    \text{Segment Density}
    =
    \frac{N_{\text{segments}}}
    {T_{\text{speech}}},
    \end{equation}
    
    where $N_{\text{segments}}$ denotes the number of student speech segments and $T_{\text{speech}}$ denotes the true speech duration in seconds. Higher values indicate that speech is fragmented into many short segments, which may reflect frequent pauses, hesitations, or disfluencies, while lower values indicate more continuous speech.

    \item \textbf{Speech density.} Speech density is defined as
    \begin{equation}
        \text{Speech Density}
        =
        \frac{T_{\text{speech}}}
        {T_{\text{total}}},
    \end{equation}

    where $T_{\text{total}}$ denotes the total recording duration.

    \item \textbf{Speech-to-silence ratio.} Speech-to-silence ratio is defined as
    \begin{equation}
        \text{Speech-to-Silence Ratio}
        =
        \frac{T_{\text{speech}}}
        {T_{\text{silence}}},
    \end{equation}

    where $T_{\text{silence}}$ denotes the total duration of silence.
\end{itemize}

Prosodic features were extracted using \texttt{NumPy}, \texttt{Parselmouth}, and \texttt{pyloudnorm}. According to our speech-language pathology collaborators, these features are clinically meaningful both for automated screening and for supporting subsequent specialist assessments.

\subsubsection{C.3.3 Articulatory Feature Engineering}

Articulatory features were designed to characterize pronunciation patterns and articulatory variability during the dictation tasks.

\begin{itemize}
    \item \textbf{Formant statistics.} The first ($F_1$) and second ($F_2$) formants were extracted from the word and nonsense-word dictation recordings. For each formant, the mean and standard deviation were computed.

    \item \textbf{Vowel-space geometry.} The extracted formants were aggregated and processed using the convex hull algorithm implemented in \texttt{SciPy}. The resulting vowel space was used to characterize articulatory range and variability, providing an implicit comparison of articulatory motion between typically developing students and those with disorders or difficulties.

    \item \textbf{Character-level Levenshtein distance.} Automatic speech recognition (ASR) was used to transcribe each recording, after which the character-level Levenshtein distance between the reference transcription and the predicted transcription was computed. Larger distances indicate greater deviations from the expected pronunciation.
\end{itemize}

To compute the Levenshtein-distance features, the authors used the \texttt{large-v3} variant of \texttt{Whisper} to transcribe the word and nonsense-word dictation recordings.

\subsubsection{C.3.4 MFCC Feature Engineering}

MFCC features were extracted using \texttt{Librosa}. The extraction parameters consisted of 13 coefficients, a window length of 20 ms, and a hop length of 10 ms.

In addition to the original MFCC coefficients, first-order and second-order derivatives were computed to capture temporal changes in the spectral representation. For each coefficient and derivative, the mean and standard deviation were calculated, yielding the final MFCC feature representation.

\subsection{C.4. Automatic Speech Recognition (ASR)}

\subsubsection{C.4.1 Data Wrangling}

The source recordings consist of the word- and nonsense-word dictation tasks and are annotated as contiguous speaker segments. To construct the ASR dataset, only segments labeled as student speech were retained, and the corresponding transcript for each recording was formed by concatenating the retained segments in chronological order. Recordings with empty transcripts after this filtering step were excluded from both training and evaluation. All audio recordings were standardized to 16 kHz mono WAV files.

\subsubsection{C.4.2 Model Settings and Hyperparameter Grid}

All trainable ASR models shared the same training configuration: a maximum of 20 epochs per fold, early stopping with a patience of 5 epochs, a learning rate of $10^{-5}$, a linear learning-rate scheduler with 50 warm-up steps, and no weight decay. Mixed-precision training and memory-efficient optimization were used to accommodate models containing up to approximately one billion parameters.

Maximum batch sizes differed across model families because of hardware constraints. In particular, the \texttt{large-v3} size of Whisper was trained on an NVIDIA A100 GPU, while the remaining sizes and architectures were all trained on an NVIDIA L4 GPU. For this ablation, model families and sizes served as the point of variation, and no hyperparameters were tuned. 

\subsubsection{C.4.3 Model Evaluation}

Character error rate (CER) served as the primary evaluation metric and was used for both early stopping and model selection across all ASR families. Word error rate (WER) was likewise reported as a secondary metric. Although each architecture used its own decoding procedure, all predictions were evaluated using a standardized scoring pipeline with text normalization.

Character error rate is defined as
\begin{equation}
\mathrm{CER}
=
\frac{S + D + I}{N_c},
\end{equation}

where $S$, $D$, and $I$ denote the numbers of substitutions, deletions, and insertions, respectively, while $N_c$ denotes the number of characters in the reference transcription.

Similarly, word error rate is defined as
\begin{equation}
\mathrm{WER}
=
\frac{S + D + I}{N_w},
\end{equation}

where $N_w$ denotes the number of words in the reference transcription.

Before evaluation, all transcriptions were normalized by lowercasing all text and removing punctuation symbols.

\subsubsection{C.4.4 Hyperparameters per Model}
Table \ref{tab:asr_hyperparameters} presents the model-specific training configurations for the ASR architectures evaluated in the ablation study. Larger models generally required smaller batch sizes, with gradient accumulation compensating for memory limitations.

\begin{table*}[t]
\centering
\footnotesize
\setlength{\tabcolsep}{6pt}

\begin{tabular}{llcccc}
\toprule
\textbf{Family} &
\textbf{Model} &
\textbf{Batch Size} &
\textbf{Grad. Accum.} &
\textbf{Grad. Checkpointing} &
\textbf{Precision} \\
\midrule

\multicolumn{6}{l}{\textbf{Whisper}} \\

& tiny           & 8 & 2  & False & FP16 \\
& base           & 8 & 2  & False & FP16 \\
& small          & 8 & 2  & False & FP16 \\
& medium         & 4 & 4  & True  & FP16 \\
& large          & 2 & 8  & True  & BF16 \\
& large-v2       & 2 & 8  & True  & BF16 \\
& large-v3       & 4 & 4  & True  & BF16 \\
& large-v3-turbo & 1 & 16 & True  & BF16 \\

\midrule

\multicolumn{6}{l}{\textbf{MMS}} \\

& mms-1b-all   & 4 & 4 & True & BF16 \\
& mms-1b-fl102 & 4 & 4 & True & BF16 \\
& mms-1b-l1107 & 4 & 4 & True & BF16 \\

\midrule

\multicolumn{6}{l}{\textbf{Wav2Vec2}} \\

& filipino-wav2vec2-l-xls-r-300m-official & 4 & 4 & True & BF16 \\

\midrule

\multicolumn{6}{l}{\textbf{NCSpeech}} \\

& fastconformer-hybrid-large & -- & -- & -- & -- \\

\bottomrule
\end{tabular}
\caption{Model-specific training configurations for the ASR architectures evaluated in the ablation study. Hyperparameters shared across all models are omitted. Dashes indicate that the corresponding hyperparameters are not applicable or not exposed by the model implementation.}
\label{tab:asr_hyperparameters}
\end{table*}

\subsection{C.5. Modified Stacked Generalization}

\subsubsection{C.5.1 Data Wrangling}

Feature extraction is performed at the student level. First, all recordings corresponding to a given student are programmatically grouped together. These recordings are subsequently passed through a unified preprocessing pipeline consisting of speaker diarization and classification, audio preprocessing, automatic speech recognition, and feature extraction.

The speaker diarization and classification pipeline is first applied to isolate student utterances from teacher speech and silence segments. The resulting student-only recordings are then preprocessed and passed to the vocal, prosodic, articulatory, and MFCC feature-engineering pipelines. In contrast, the original, non-preprocessed recordings are retained for automatic speech recognition to avoid introducing transcription artifacts.

Formally, let
\begin{equation}
\mathcal{R}_i = \{r_1, r_2, \ldots, r_n\}
\end{equation}
denote the set of recordings associated with student $i$. The feature-engineering pipeline transforms $\mathcal{R}_i$ into a student-level feature vector
\begin{equation}
\mathbf{x}_i =
\left[
\mathbf{x}_i^{\text{vocal}},
\mathbf{x}_i^{\text{prosody}},
\mathbf{x}_i^{\text{articulation}},
\mathbf{x}_i^{\text{MFCC}}
\right],
\end{equation}
where $\mathbf{x}_i^{\text{vocal}}$, $\mathbf{x}_i^{\text{prosody}}$, $\mathbf{x}_i^{\text{articulation}}$, and $\mathbf{x}_i^{\text{MFCC}}$ denote the vocal, prosodic, articulatory, and MFCC feature sets, respectively.

To accommodate incomplete recordings and skipped tasks, the pipeline automatically identifies missing tasks and imputes feature values according to feature type. For non-negative measures, the missing value is represented as $-1$ to explicitly indicate task absence. For MFCC-based features, a synthetic five-second silent recording is generated to preserve dimensional consistency. All remaining missing values are imputed with zero.

\subsubsection{C.5.2 Model Settings and Hyperparameter Grid}

The modified stacked generalization framework consists of multiple experts and a single meta-learner. The experts correspond to individual models trained on specific feature groups, while the meta-learner combines the calibrated predictions of the experts into a final prediction.

Unless otherwise specified, all model settings for both the experts and the meta-learner follow the default implementations provided by \texttt{Scikit-Learn}. Table~\ref{tab:hyperparameter_grids} presents the hyperparameter search grids used during model selection.

\begin{table*}[t]
\centering
\footnotesize
\setlength{\tabcolsep}{6pt}

\begin{tabular}{lll}
\toprule
\textbf{Model} & \textbf{Hyperparameter} & \textbf{Search Values} \\
\midrule

\multirow{2}{*}{Lasso}
& $C$ & \{0.001, 0.01, 0.1, 1.0, 10.0\} \\
& max\_iter & \{500, 1000\} \\

\midrule

\multirow{3}{*}{SVM}
& $C$ & \{0.1, 1.0, 10.0\} \\
& kernel & \{\texttt{linear}, \texttt{rbf}\} \\
& gamma & \{\texttt{scale}, \texttt{auto}\} \\

\midrule

\multirow{4}{*}{Random Forest}
& n\_estimators & \{100, 300\} \\
& max\_depth & \{\texttt{None}, 5, 10\} \\
& min\_samples\_split & \{2, 5\} \\
& max\_features & \{\texttt{sqrt}, \texttt{log2}\} \\

\midrule

\multirow{5}{*}{XGBoost}
& n\_estimators & \{100, 300\} \\
& max\_depth & \{3, 6\} \\
& learning\_rate & \{0.01, 0.1\} \\
& subsample & \{0.8, 1.0\} \\
& colsample\_bytree & \{0.8, 1.0\} \\

\midrule

\multirow{4}{*}{Meta-learner}
& penalty & \{\texttt{None}, \texttt{L1}, \texttt{L2}, \texttt{Elastic Net}\} \\
& $C$ & \{0.001, 0.01, 0.1, 1.0, 10.0\} \\
& l1\_ratio & \{0.2, 0.4, 0.6, 0.8\} \\
& max\_iter & \{500, 1000\} \\

\bottomrule
\end{tabular}
\caption{Hyperparameter search grids used for model selection.}
\label{tab:hyperparameter_grids}

\end{table*}

\subsubsection{C.5.3 Model Calibration and Threshold Tuning}

The experts are calibrated using Platt scaling. Specifically, a logistic regression model without regularization is fitted on the out-of-fold predictions generated by each expert model. Let $s_i$ denote the raw output score of an expert for sample $i$. The calibrated probability is computed as
\begin{equation}
p_i =
\frac{1}
{1 + \exp \left( As_i + B \right)},
\end{equation}
where $A$ and $B$ are parameters learned during calibration.

The calibrated probabilities produced by the experts are concatenated to form the input feature space of the meta-learner:
\begin{equation}
\mathbf{z}_i =
[p_i^{(1)}, p_i^{(2)}, \ldots, p_i^{(m)}],
\end{equation}
where $m$ denotes the number of experts.

For the meta-learner, calibration is likewise performed using Platt scaling. However, calibration is conducted in a leave-one-out fashion, where the calibrated probabilities are generated from leave-one-out predictions to obtain unbiased probability estimates.

Classification thresholds are tuned independently for both experts and meta-learners. Given a decision threshold $\tau$, the predicted class is defined as
\begin{equation}
\hat{y}_i =
\begin{cases}
1, & p_i \ge \tau, \\
0, & p_i < \tau.
\end{cases}
\end{equation}

Threshold selection is performed by constructing the precision--recall curve and selecting the threshold that maximizes the F1 score.

\subsubsection{C.5.4 Model Evaluation}

Experts and meta-learners are evaluated using PR-AUC as the primary model-selection criterion, while F1 score was used as the primary evaluation metric after model selection.

PR-AUC was used to ensure that the chosen experts and meta-learners have good precision-recall trade-offs across varying thresholds, allowing for a fairer comparison across models by changing the thresholds and finding the most optimal performance for each model.

Although screening systems generally prioritize recall to maximize the detection of high-risk individuals, F1 score was selected as the primary evaluation metric because the screening context requires balancing false negatives and false positives. Excessive false positives may lead to unnecessary concern among parents and educators, while excessive false negatives may prevent students from receiving timely interventions. Consequently, F1 score provides a balanced evaluation criterion for the proposed screening framework.

\subsubsection{C.5.5 Chosen Hyperparameters per Model}

Table~\ref{tab:selected_hyperparameters} presents the selected hyperparameters for each expert and the meta-learner.

\begin{table*}[t]
\centering
\footnotesize
\setlength{\tabcolsep}{6pt}

\begin{tabular}{llll}
\toprule
\textbf{Disorder} & \textbf{Feature Group} & \textbf{Model} & \textbf{Selected Hyperparameters} \\
\midrule

\multirow{5}{*}[-9.0em]{LD}
& Vocal
& SVM
&
\begin{tabular}[t]{@{}l@{}}
Class weight = Balanced\\
$C = 0.1$\\
Kernel = RBF\\
$\gamma =$ auto\\
Aggregation = Median
\end{tabular}
\\

& Prosody
& XGBoost
&
\begin{tabular}[t]{@{}l@{}}
$n_{\mathrm{estimators}} = 300$\\
Max depth = 6\\
Learning rate = 0.01\\
Subsample = 0.8\\
Colsample\_bytree = 1.0\\
Aggregation = Median
\end{tabular}
\\

& Articulation
& Lasso
&
\begin{tabular}[t]{@{}l@{}}
Class weight = Inverse square root\\
$C = 0.1$\\
Max iterations = 1000\\
Aggregation = Mean
\end{tabular}
\\

& MFCC
& Random Forest
&
\begin{tabular}[t]{@{}l@{}}
Class weight = Balanced\\
$n_{\mathrm{estimators}} = 100$\\
Max depth = 5\\
Min samples split = 5\\
Max features = sqrt\\
Aggregation = Mean
\end{tabular}
\\

& Meta-learner
& Ridge
&
\begin{tabular}[t]{@{}l@{}}
Class weight = Inverse square root\\
Penalty = L2\\
$C = 0.001$\\
Max iterations = 1000\\
Fit intercept = False
\end{tabular}
\\

\midrule

\multirow{5}{*}[-9.0em]{CD}
& Vocal
& XGBoost
&
\begin{tabular}[t]{@{}l@{}}
$n_{\mathrm{estimators}} = 100$\\
Max depth = 6\\
Learning rate = 0.01\\
Subsample = 0.8\\
Colsample\_bytree = 1.0\\
Aggregation = Mean
\end{tabular}
\\

& Prosody
& XGBoost
&
\begin{tabular}[t]{@{}l@{}}
$n_{\mathrm{estimators}} = 300$\\
Max depth = 3\\
Learning rate = 0.1\\
Subsample = 1.0\\
Colsample\_bytree = 0.8\\
Aggregation = Mean
\end{tabular}
\\

& Articulation
& SVM
&
\begin{tabular}[t]{@{}l@{}}
Class weight = Inverse square root\\
$C = 0.1$\\
Kernel = RBF\\
$\gamma =$ auto\\
Aggregation = Mean
\end{tabular}
\\

& MFCC
& Random Forest
&
\begin{tabular}[t]{@{}l@{}}
Class weight = Inverse square root\\
$n_{\mathrm{estimators}} = 300$\\
Max depth = 5\\
Min samples split = 5\\
Max features = sqrt\\
Aggregation = Mean
\end{tabular}
\\

& Meta-learner
& Ridge
&
\begin{tabular}[t]{@{}l@{}}
Class weight = Inverse square root\\
Penalty = L2\\
$C = 0.01$\\
Max iterations = 1000\\
Fit intercept = False
\end{tabular}
\\

\bottomrule
\end{tabular}
\caption{Selected hyperparameters for the best-performing base learners and meta-learners.}
\label{tab:selected_hyperparameters}
\end{table*}

\subsection{C.6. SHAP Value Generation and Interpretability}
Given that each expert model was trained independently across different folds, SHAP values were first computed separately for each fold-specific model and then aggregated through post-processing. Specifically, the mean or median SHAP value across folds was computed to obtain a single feature-attribution score per feature, thereby providing a more robust estimate of feature importance that is less sensitive to the particular training partition.

For all explainers, a background sample size of 150 instances was used. SHAP analysis was performed only for the vocal, prosodic, and articulatory experts. Although SHAP can technically be applied to MFCC-based models, the resulting explanations are considerably less intuitive due to the abstract and high-dimensional nature of MFCC representations. Consequently, MFCC experts were excluded from the explainability analysis.

For the meta-learner, a simpler interpretation strategy was adopted. Since all expert outputs were calibrated using Platt scaling, each expert probability was interpreted as a domain-specific risk estimate. In particular, an expert was considered to indicate elevated risk whenever its calibrated probability exceeded $0.50$. This allowed the meta-learner's predictions to be decomposed into contributions from the vocal, prosodic, and articulatory domains.

Table \ref{tab:shap_explainers} summarizes the SHAP explainers used for each expert model.

\begin{table}[H]
\centering
\footnotesize
\setlength{\tabcolsep}{6pt}

\begin{tabular}{lll}
\toprule
\textbf{Disorder} & \textbf{Feature Group} & \textbf{SHAP Explainer} \\
\midrule

\multirow{3}{*}{LD}
& Vocal & PermutationExplainer \\
& Prosody & Explainer \\
& Articulation & LinearExplainer \\

\midrule

\multirow{3}{*}{CD}
& Vocal & Explainer \\
& Prosody & Explainer \\
& Articulation & PartitionExplainer \\

\bottomrule
\end{tabular}
\caption{SHAP explainers used for each expert model.}
\label{tab:shap_explainers}
\end{table}

Different explainers were required for the articulatory experts because the underlying models differed between the two screening tasks. The learning-disorder articulatory expert used a Lasso model, for which \texttt{LinearExplainer} is specifically designed. In contrast, the learning-disorder vocal expert and communication-disorder articulatory expert used Support Vector Machine models, which is not directly supported by the generic \texttt{Explainer} interface; therefore, \texttt{PermutationExplainer} and \texttt{PartitionExplainer} were used instead, respectively.

\subsection{C.7. Automated Pipeline}

The automated pipeline is deployed on the cloud using a collection of periodically (everyday) executed Cloud Run services. Starting from the uploaded audio recordings, the pipeline performs speaker diarization and classification, speech transcription, disability-risk scoring, and interpretability analysis before storing the resulting artifacts in backend databases (e.g., Google BigQuery). These outputs are subsequently visualized through the web dashboard for teachers and specialists.

The pipeline consists of the following services:

\begin{itemize}
    \item \textbf{Diarization and Classification Service.} This service executes the speaker diarization and speaker classification pipeline to isolate student speech from teacher speech and silence segments.

    \item \textbf{Transcription Service.} This service transcribes the student utterances obtained from the previous stage using the selected automatic speech recognition pipeline.

    \item \textbf{Disability Risk Scoring Service.} This service extracts the vocal, prosodic, articulatory, and MFCC features from the processed recordings and executes the modified stacked generalization pipeline to generate the learning-disorder and communication-disorder risk scores.

    \item \textbf{Interpretability Service.} This service generates feature attributions and explanations using SHAP and converts them into human-readable insights that are subsequently displayed in the web dashboard.
\end{itemize}

The services communicate through intermediate artifacts stored in cloud storage and backend databases, allowing each component to execute independently and scale according to computational demand. After all stages have been completed, the generated transcriptions, risk scores, and interpretability outputs are stored in Google BigQuery and visualized through the web dashboard.

Due to the computationally intensive nature of SHAP computation, particularly when aggregating explanations across multiple fold-specific experts, the interpretability service employs Python's \texttt{multiprocessing} library. Specifically, the \texttt{spawn} start method is used to ensure process isolation and prevent conflicts arising from shared access to model artifacts and intermediate data structures. At most ten child processes are spawned during each execution.

The cloud services are designed to be stateless, allowing individual pipeline stages to fail and retry independently without affecting the execution of the remaining services. This design also enables the pipeline to scale horizontally as the number of processed recordings increases.

\section{D. Dashboard}

The dashboard consists of three main views: the geospatial view, the descriptive view, and the AI analysis view. These views provide stakeholders with population-level summaries, regional analyses, and student-level interpretations of the screening results.

\subsection{D.1. Dashboard Architecture}

The dashboard backend is deployed using Firebase App Hosting and integrates multiple Google Cloud Platform services. Structured screening results, extracted features, and model outputs are stored in Google BigQuery, while audio recordings are stored in Google Cloud Storage. Communication between the frontend and backend services is handled through a \texttt{FastAPI} application programming interface (API).

The dashboard frontend is implemented using \texttt{Next.js}, which provides interactive visualizations and interfaces for both aggregate and student-level analyses.

\subsection{D.2. Geospatial View}

This view visualizes the distribution of screened students and predicted risks across the Philippines using heatmaps at different administrative levels, including regions, provinces, municipalities, and cities.

The following filters are available:
\begin{itemize}
    \item administrative level;
    \item school year;
    \item sex;
    \item disorder or difficulty type; and
    \item risk-threshold sliders.
\end{itemize}

The risk-threshold sliders allow stakeholders to adjust the classification thresholds according to operational constraints. Increasing the threshold produces more conservative predictions with fewer false positives, whereas decreasing the threshold yields less conservative predictions with higher recall.

This is used by ministerial/departmental administrators to visually identify the higher-risk administrative areas where specialists can be deployed.

\subsection{D.3. Descriptive View}

This view provides traditional dashboard visualizations summarizing the screening results, including:

\begin{itemize}
    \item total number of screened students;
    \item total number of students identified as at risk;
    \item regions or schools with the highest risk prevalence;
    \item distribution of disorder and difficulty risks;
    \item top seven regions or schools with the highest number of at-risk learners;
    \item sex distribution; and
    \item age distribution.
\end{itemize}

In addition to the filters available in the geospatial view, the descriptive view includes a region filter. When all regions are selected, the visualizations summarize statistics at the regional level. When a specific region is selected, the visualizations are automatically updated to present school-level statistics within that region.

This is used by ministerial/departmental administrators to analytically identify the higher-risk regions and the schools in these higher-risk regions where specialists can be deployed. 

\subsection{D.4. AI Analysis View}

The AI analysis view provides student-level analyses and interpretations of the screening results. The view supports filtering by region, school, school year, disorder or difficulty type, and risk thresholds.

The AI analysis interface consists of the following components:

\begin{itemize}

    \item \textbf{Student Selection Component.}

    This component displays the list of students that satisfy the currently selected filters. Specialists may select individual students to inspect their screening results and supporting analyses.

    \item \textbf{Speaker Diarization and Classification Component.}

    This component visualizes the outputs of the speaker diarization and speaker classification pipeline. It includes speaker distributions, speaker timestamps, a session timeline, student-only audio playback, and full-session audio playback.

    \item \textbf{Vocal Analysis Component.}

    This component presents the outputs of the vocal expert, including SHAP-based feature contributions and the predicted probabilities for each disorder or difficulty category.

    \item \textbf{Prosodic Analysis Component.}

    This component presents the outputs of the prosodic expert, including SHAP feature contributions and the corresponding risk probabilities.

    \item \textbf{Articulatory Analysis Component.}

    This component presents the outputs of the articulatory expert. It includes:

    \begin{itemize}
        \item playback of individual word and nonword recordings;
        \item automatic pronunciation assessment using a character-level Levenshtein-distance threshold of $0.5$;
        \item the student's vowel-space visualization; and
        \item SHAP feature contributions.
    \end{itemize}

    The predicted probabilities for each disorder or difficulty are likewise displayed.

    \item \textbf{MFCC Analysis Component.}

    This component presents the outputs of the MFCC expert. Instead of displaying SHAP explanations, the interface visualizes the Mel spectrogram from which the MFCC features were derived. The disorder and difficulty probabilities predicted by the MFCC expert are likewise shown.

    \item \textbf{Risk Summary Component.}

    This component summarizes the final predictions generated by the meta-learner. The interface includes:

    \begin{itemize}
        \item overall disorder and difficulty risk predictions;
        \item radar charts showing the probabilities produced by each expert model; and
        \item a feature-domain breakdown indicating which feature groups contribute most strongly to the predicted risks.
    \end{itemize}

    These summaries provide specialists with an overview of the student's risk profile and highlight the feature domains that may require further assessment.

\end{itemize}

Aside from providing a summary of \textbf{SABAY}'s analytical results to the specialists, this is also used by specialists to prioritize assessments and interventions relating to the speech domains that elevate the disorder risk of a given learner.

\section{E. User Experience Survey}

\subsection{E.1. Survey Instrument}

The pretest survey was designed to assess the test administrators' perceptions of the existing screening procedures used by the Department of Education (DepEd), whereas the post-test survey was designed to evaluate their experiences with \textbf{SABAY}. Both surveys assessed the following dimensions:

\begin{itemize}
    \item ease of administration;
    \item cost-efficiency;
    \item time-efficiency;
    \item understandability of instructions;
    \item enjoyability of the test;
    \item rapport-building;
    \item alignment with the target grade demographic;
    \item alignment with the screening objectives;
    \item cultural and technological alignment; and
    \item sense of fulfillment.
\end{itemize}

\subsection{E.2. Administration Protocol}

The survey participants consisted of the five test administrators who facilitated the administration of \textbf{SABAY} in the two participating schools.

The pretest survey was administered one week before the actual data-collection sessions, while the post-test survey was administered one day after the completion of the test administration. To enable paired statistical analyses, identifying information, such as the participants' names, was collected solely for the purpose of matching pretest and post-test responses.

Before answering the survey questions, the test administrators were asked whether they were sufficiently familiar with the screening procedures currently employed by the Department of Education. Participants who indicated that they were unfamiliar with the existing procedures were instructed to answer the survey items based on their perceptions of those screening tools.

After both surveys had been completed, the pretest and post-test responses of each participant were paired and used for subsequent statistical analysis.

\subsection{E.3. Statistical Analysis}

The Wilcoxon signed-rank test was used to compare the pretest and post-test responses for each survey dimension. For each dimension, the null and alternative hypotheses are defined as follows:
\begin{equation}
H_0: \tilde{x}_{\mathrm{DepEd}} = \tilde{x}_{\mathrm{SABAY}},
\end{equation}
\begin{equation}
H_1: \tilde{x}_{\mathrm{SABAY}} > \tilde{x}_{\mathrm{DepEd}},
\end{equation}
where $\tilde{x}_{\mathrm{DepEd}}$ denotes the median score assigned to the existing Department of Education screening tools and $\tilde{x}_{\mathrm{SABAY}}$ denotes the median score assigned to \textbf{SABAY}.

A significance level of $\alpha = 0.10$ was adopted. A relatively lenient significance threshold was chosen because the survey evaluates the subjective experiences of the test administrators rather than clinically sensitive outcomes.

\subsection{E.4. Complete Results}

Table~\ref{tab:complete_wilcoxon_results} presents the complete Wilcoxon signed-rank test results, including the test statistic $W$ and the corresponding $p$-value for each survey dimension.

\begin{table}[H]
\centering
\footnotesize
\setlength{\tabcolsep}{5pt}

\begin{tabular}{lcc}
\toprule
\textbf{Dimension} & $\mathbf{W}$ & $\mathbf{p}$ \\
\midrule

Ease of Administration & 1.5 & 0.09375 \\
Cost-efficiency & 1.0 & 0.12500 \\
Time-efficiency & 1.5 & 0.09375 \\
Understandability of Instructions & 12.5 & 0.96875 \\
Enjoyability of Test & 6.0 & 0.43750 \\
Rapport-building & 1.5 & 0.37500 \\
Alignment with Grade Demographic & 7.5 & 0.87500 \\
End Goal Alignment & 0.0 & 0.06250 \\
Cultural and Technological Alignment & 4.0 & 0.25000 \\
Sense of Fulfillment & 0.0 & 0.06250 \\

\bottomrule
\end{tabular}
\caption{Wilcoxon signed-rank test results for each survey dimension.}
\label{tab:complete_wilcoxon_results}
\end{table}

\section{F. Technical Specifications}

\subsection{F.1. Software}

The experiments were implemented using \texttt{Librosa} 0.11.0, \texttt{Praat-Parselmouth} 0.4.7, \texttt{NumPy} 1.26.4, \texttt{Pandas} 2.3.3, \texttt{PyAnnote-Audio} 4.0.4, \texttt{NeMo Toolkit} 2.7.0, \texttt{PyTorch} 2.10.0, \texttt{CUDA} 12.4, OpenAI Whisper (2025-06-25), \texttt{Faster-Whisper} 1.2.1, and \texttt{Scikit-Learn} 1.7.2.

Because several libraries have incompatible dependencies, the experiments were executed in separate virtual environments to ensure software isolation and reproducibility.

\subsection{F.2. Hardware}

The experiments were conducted on two hardware configurations:

\begin{itemize}
    \item an Intel Cascade Lake CPU with 8 virtual CPUs, 32 GB of RAM, and an NVIDIA L4 GPU; and
    \item an Intel Cascade Lake CPU with 12 virtual CPUs, 85 GB of RAM, and an NVIDIA A100 GPU.
\end{itemize}

The NVIDIA L4 configuration was primarily used for computationally efficient models, whereas larger models, such as Whisper \texttt{large-v3}, were trained using the NVIDIA A100 configuration.

\subsection{F.3. Reproducibility}

To ensure reproducibility, all experiments were executed using a fixed random seed of 42. The following script was used to initialize the random number generators and enforce deterministic behavior whenever supported by the underlying libraries.

\begin{lstlisting}[language=Python]
import os
import random

import lightning.pytorch as pl
import numpy as np
import torch

seed = 42

os.environ["CUBLAS_WORKSPACE_CONFIG"] = \
":4096:8"

def set_seed(seed):
    random.seed(seed)

    np.random.seed(seed)

    torch.manual_seed(seed)
    torch.cuda.manual_seed(seed)
    torch.cuda.manual_seed_all(seed)

    torch.backends.cudnn.deterministic = True
    torch.backends.cudnn.benchmark = False

    torch.use_deterministic_algorithms(True)

    os.environ["PYTHONHASHSEED"] = str(seed)

    pl.seed_everything(seed, workers=True)
\end{lstlisting}

The reproducibility protocol fixes the random states used by Python, NumPy, and PyTorch, enables deterministic CUDA kernels whenever possible, and enforces deterministic algorithms in supported operations.

However, deterministic execution was disabled for certain NVIDIA NeMo architectures, such as Sortformer and NCSpeech (FastConformer), because some of their internal operations do not support deterministic execution. Consequently, minor variations between runs may still occur for these architectures.

\end{document}